\documentclass{article}

\newif\ifshowauthors          \showauthorsfalse
\newif\ifarxiv               \arxivtrue
\newif\ifworkshop             \workshoptrue       
\newif\ifincludeack           \includeackfalse
\newif\ifincludeaidisclosure  \includeaidisclosuretrue
\newif\ifincludeimpact        \includeimpactfalse

\usepackage[T1]{fontenc}
\usepackage[utf8]{inputenc}
\usepackage{microtype}
\usepackage{graphicx}

\usepackage{amsmath}
\usepackage{amssymb}
\usepackage{mathtools}

\usepackage[table]{xcolor}
\usepackage{booktabs}
\usepackage{multirow}
\usepackage{makecell}
\usepackage{array}
\usepackage{adjustbox}

\usepackage[most]{tcolorbox}
\usepackage{fancyvrb}
\usepackage{placeins}
\usepackage{enumitem}

\usepackage{hyperref}

\ifarxiv\showauthorstrue\fi

\ifshowauthors
  \usepackage[preprint]{icml2027}
\else
  \usepackage{icml2027}
\fi

\makeatletter

\ifworkshop
  \hypersetup{pdfsubject={Workshop manuscript}}
\else
  \hypersetup{pdfsubject={Preprint}}
\fi

\ifworkshop
  \ifshowauthors\else
    \renewcommand{\Notice@String}{Preliminary work. Under review. Do not distribute.}
  \fi
\fi

\makeatother

\ifdefined\pdfsuppressptexinfo
\fi

\ifshowauthors\else
  \AtBeginDocument{\hypersetup{pdfauthor={Anonymous Authors}, pdfcreator={LaTeX}}}
\fi

\ifarxiv
  \makeatletter
  \renewcommand{\printAffiliationsAndNotice}[1]{\global\icml@noticeprintedtrue%
    \stepcounter{@affiliationcounter}%
    {\let\thefootnote\relax\footnotetext{\hspace*{-\footnotesep}\ificmlshowauthors #1\fi%
        \forloop{@affilnum}{1}{\value{@affilnum} < \value{@affiliationcounter}}{%
          \textsuperscript{\arabic{@affilnum}}\csname @affilname\the@affilnum\endcsname}.%
        \ifdefined\icmlcorrespondingauthor@text
          { }Correspondence to: \icmlcorrespondingauthor@text.%
        \fi}}}
  \makeatother
  \hypersetup{pdfsubject={}}
\fi

\definecolor{HeatNeg}{HTML}{E8553E}     
\definecolor{HeatPos}{HTML}{1E9E5A}     
\definecolor{LossText}{HTML}{C0392B}
\definecolor{GainText}{HTML}{1B7F4A}
\definecolor{FrameGray}{HTML}{666666}   

\definecolor{OptAdamW}{HTML}{EB6834}    
\definecolor{OptMuon}{HTML}{2A78D6}     
\definecolor{OptPH}{HTML}{1BAF7A}       

\definecolor{FindingAccent}{rgb}{0,0.08,0.45}   
\definecolor{FindingBack}{HTML}{F2F4F9}

\newcounter{findingctr}
\tcbset{findingstyle/.style={enhanced,
  colback=FindingBack, colframe=FindingAccent, breakable,
  boxrule=0pt, leftrule=2pt, sharp corners,
  left=5pt, right=5pt, top=3pt, bottom=3pt,
  before skip=6pt, after skip=6pt,
  fontupper={\small\clubpenalty=10000\relax\widowpenalty=10000\relax}}}
\newtcolorbox{finding}[1]{findingstyle,
  before upper={\refstepcounter{findingctr}\textbf{\color{FindingAccent}Finding~\thefindingctr.~#1}\par\nobreak\smallskip}}
\newtcolorbox{findingx}[2]{findingstyle,
  before upper={\textbf{\color{FindingAccent}Finding~#1.~#2}\par\nobreak\smallskip}}

\newcommand{\pp}{\,pp}

\newcommand{\AppendixSetup}{%
  \counterwithin{figure}{section}%
  \counterwithin{table}{section}%
  \renewcommand{\thefigure}{\thesection\arabic{figure}}%
  \renewcommand{\thetable}{\thesection\arabic{table}}%
  \raggedbottom
  \renewcommand{\topfraction}{0.95}%
  \renewcommand{\bottomfraction}{0.9}%
  \renewcommand{\textfraction}{0.05}%
  \renewcommand{\floatpagefraction}{0.85}}

\newcommand{\PaperTitle}{Continual Learning Without Forgetting?\texorpdfstring{\\}{} An Empirical Study of Optimizer Choice}
\newcommand{\PaperRunningTitle}{Continual Learning Without Forgetting? An Empirical Study of Optimizer Choice}
\newcommand{\PaperAffiliationLine}{Fujitsu Research of India}
\newcommand{\PaperKeywords}{continual learning, LoRA, optimizers, Muon, catastrophic forgetting, adapter merging}

\newcommand{\PaperAuthorBlock}{%
  \ifshowauthors
    \begin{icmlauthorlist}
      \icmlauthor{Ayush Singh}{fri}
      \icmlauthor{Ishan Jindal}{fri}
      \icmlauthor{Mahesh Chandran}{fri}
    \end{icmlauthorlist}
    \ifarxiv
      \vskip -0.06in
      \begin{center}\PaperAffiliationLine\end{center}
      \vskip -0.08in
    \fi
    \icmlaffiliation{fri}{Fujitsu Research India Private Limited, Bengaluru, India}
    \icmlcorrespondingauthor{Ayush Singh}{ayush.singh@fujitsu.com}
    \icmlcorrespondingauthor{Ishan Jindal}{ishan.jindal@fujitsu.com}
    \icmlcorrespondingauthor{Mahesh Chandran}{Mahesh.Chandran@fujitsu.com}
  \else
    \begin{icmlauthorlist}
      \icmlauthor{Anonymous}{anon}
    \end{icmlauthorlist}
    \icmlaffiliation{anon}{Anonymous}
    \icmlcorrespondingauthor{Anonymous}{anonymous}
  \fi
}

\icmltitlerunning{\PaperRunningTitle}

\begin{document}

\twocolumn[
  \icmltitle{\PaperTitle}
  \PaperAuthorBlock
  \icmlkeywords{\PaperKeywords}
  \vskip 0.3in
]

\printAffiliationsAndNotice{}

\begin{abstract}
Muon, an optimizer that orthogonalizes its updates, has shown promising retention in continual learning. We ask whether this reflects better preservation of existing capabilities or simply weaker adaptation. On Llama-3.2-3B-Instruct, we train LoRA adapters with AdamW, Whole Muon and Per-Head Muon on medical, legal and code data at four ranks, using a shared learning rate. Both Muon variants retain more out-of-domain performance, but they also reduce the training-domain validation loss far less; pooled across 36 specialists, stronger adaptation goes with greater forgetting ($\rho=-0.92$). Muon takes smaller update steps that spread over more singular directions, yet neither property alone explains retention. In sequential Medical$\to$Legal$\to$Code training, the Muon variants keep more general performance but at rank 32 lose about 15 percentage points on Code execution, with one-fifth of their direct outputs failing to parse. Domain-specific response formats can also break answer extraction and inflate measured forgetting. Merging independently trained adapters preserves general performance better than sequential training in all 24 three-domain comparisons. Optimizers for continual learning should be compared at matched adaptation strength.

\end{abstract}

\section{Introduction}
\label{sec:introduction}

A model adapted to medical tasks may later need to read legal documents or write code. Ideally, it should learn each new domain without losing what it could already do. Low-Rank Adaptation (LoRA) makes such domain adaptation cheap by training small low-rank updates while the pretrained weights stay frozen \citep{hu2022lora}, but even LoRA adapters can degrade unrelated capabilities \citep{biderman2024lora}.

Continual-learning methods usually limit this interference with regularization, replay or orthogonal parameter subspaces \citep{shi2025continual,wang2023orthogonal}. The optimizer is a less studied factor. Muon orthogonalizes momentum updates at the matrix level \citep{liu2025muon}, and recent work reports that it can rival dedicated continual-learning methods and relates this to the geometry of its updates \citep{sincari2026muon}. A strong retention result has two possible readings, however. The optimizer may protect existing capabilities, or it may simply change the model less. \citet{biderman2024lora} observe this trade-off for LoRA itself: it forgets less than full fine-tuning but also learns less.

We therefore ask: \emph{does Muon forget less because it preserves existing capabilities better, or because it adapts less?} To answer this, we measure adaptation and retention together. We compare AdamW \citep{loshchilov2019adamw}, Whole Muon and a per-head variant (PH-Muon) on Llama-3.2-3B-Instruct \citep{dubey2024llama3} across three domains and four LoRA ranks, in single-domain, sequential and merged settings. Our contributions are:
\begin{itemize}[itemsep=1pt, topsep=2pt, parsep=0pt, leftmargin=*]
\item We show that, under a shared training configuration, the Muon variants' retention advantage coincides with much weaker adaptation, and that adaptation strength and forgetting are strongly correlated across optimizers.
\item We relate these differences to update magnitude and stable rank, and show that neither property alone explains retention.
\item We show that better retention during sequential training can coincide with failed specialization, that response-format interference inflates measured forgetting, and that merging independently trained adapters preserves general performance better than sequential training in our three-domain setting.
\end{itemize}

\paragraph{Related work.}
O-LoRA constrains sequential task updates to orthogonal subspaces \citep{wang2023orthogonal}; we instead study the optimizer without an explicit continual-learning objective. \citet{qu2026muon} examine fine-tuning Adam-pretrained models with Muon and link optimizer mismatch to update strength, and the Kimi K3 report studies head-wise orthogonalization \citep{kimiteam2026kimi}. \citet{sincari2026muon} pair incremental LoRA with Muon on continual-learning task sequences; we adapt one instruction-tuned model to three broad domains and measure how far each optimizer adapts, not only what it retains. Task arithmetic, TIES-Merging and continual LoRA merging combine independently learned updates \citep{ilharco2023task,yadav2023ties,qiao2026merge}; we compare such merges with sequential training under each optimizer.

\section{Experimental Design}
\label{sec:design}

Our design isolates the optimizer: every adapter sees the same data, in the same order, from the same initialization, with the same training budget. The only difference is how parameters are updated.

\paragraph{Model and adapters.}
We freeze Llama-3.2-3B-Instruct and train LoRA adapters on all attention and feed-forward projections of its 28 layers, with $W=W_0+\frac{\alpha}{r}BA$, ranks $r\in\{8,16,32,64\}$ and $\alpha=r$. Each domain receives 313 optimizer steps at an effective batch size of 16, with a peak learning rate of $10^{-5}$ (3\% linear warm-up, then linear decay) shared by all optimizers and training seed~42. We deliberately keep this schedule fixed rather than tuning it per optimizer, and measure how far each optimizer gets with it.

\paragraph{Optimizers.}
\emph{AdamW} updates each parameter from element-wise moment estimates ($\beta_1{=}0.9$, $\beta_2{=}0.999$). \emph{Whole Muon} applies Nesterov momentum to each LoRA factor and approximately orthogonalizes the update with five Newton--Schulz iterations. \emph{PH-Muon} orthogonalizes the query, key and value $B$ factors separately per attention head, changing 84 of the 392 LoRA tensors. Weight decay is zero. Appendix~\ref{sec:methodology} gives the full update rules.

\paragraph{Domains and data.}
We train on Medical-O1 reasoning data \citep{chen2025huatuogpto1}, the Domaino1s CoT-legal-2k set \citep{chu2025domaino1s} and KodCode-V1 Python tasks \citep{xu2025kodcode}. All targets were written by GPT-4o, and we keep their response formats, including Domaino1s' reasoning tags. Evaluation uses MedMCQA \citep{pal2022medmcqa}, 18 LegalBench tasks \citep{guha2023legalbench}, 1,000 held-out KodCode problems scored by unit tests, a Commonsense pool of ARC-Challenge, closed-book BoolQ, HellaSwag and PIQA \citep{clark2018arc,clark2019boolq,zellers2019hellaswag,bisk2020piqa}, and MATH-500 \citep{lightman2024verify}. Every adapter is evaluated with direct-answer (Direct) and chain-of-thought (CoT) prompts over three decoding seeds (Appendix~\ref{app:data-eval}).

\paragraph{Adaptation settings.}
We train three \emph{independent specialists}, one per domain. In \emph{sequential adaptation}, one adapter is trained on Medical, then Legal, then Code, carrying its weights forward with fresh optimizer state and a restarted schedule at each stage. In \emph{additive merging}, we average the updates of independently trained specialists ($\frac1k\sum_i B_iA_i$), which yields an adapter of rank $2r$ or $3r$. Together these give 84 configurations: three optimizers, four ranks, and seven settings (three specialists, two sequential checkpoints and two merges).

\paragraph{Measures.}
We keep learning and retention separate. \emph{Adaptation strength} is the reduction in validation loss on the training domain. \emph{Downstream performance} is the score on the domain's benchmark, since lower loss need not mean better task performance. \emph{Out-of-domain (OOD) change} is the mean score change from the base model, in percentage points (pp), on benchmarks outside the training domains. \emph{General change} is the mean change on Commonsense and MATH-500, which stays comparable across sequential stages. Intervals are paired bootstrap 95\% intervals over evaluation items; with one training seed they capture evaluation uncertainty only.

\section{Results}
\label{sec:results}

\subsection{Does Muon Forget Less, or Learn Less?}
\label{sec:learn-retain}

We first compare the specialists, where each adapter learns one domain from the base model. Both Muon variants retain more OOD performance than AdamW in every domain (Table~\ref{tab:brief}). The gap is largest for Legal: at rank 32, Whole Muon loses 0.9\pp{} on unrelated benchmarks against 9.3\pp{} for AdamW. Its Legal validation loss, however, falls by only 0.126 nats against 0.431, about 29\% of AdamW's reduction. Better retention comes with weaker adaptation.

\begin{table}[t]
\centering
\small
\setlength{\tabcolsep}{3.2pt}
\renewcommand{\arraystretch}{1.1}
\begin{tabular}{@{}l ccc >{\columncolor{gray!10}}c >{\columncolor{gray!10}}c >{\columncolor{gray!10}}c@{}}
\toprule
 & \multicolumn{3}{c}{\cellcolor{cyan!10}\textbf{Val.-loss reduction (nats)}}
 & \multicolumn{3}{c}{\cellcolor{gray!10}\textbf{OOD change (pp)}} \\
\cmidrule(lr){2-4}\cmidrule(lr){5-7}
\textbf{Domain} & AdamW & \makecell{Whole\\Muon} & \makecell{PH-\\Muon} & AdamW & \makecell{Whole\\Muon} & \makecell{PH-\\Muon} \\
\midrule
Medical & 0.310 & 0.073 & 0.069 & $-2.2$ & $-0.3$ & $-0.1$ \\
Legal   & 0.431 & 0.126 & 0.118 & $-9.3$ & $-0.9$ & $-0.7$ \\
Code    & 0.094 & 0.046 & 0.044 & $-4.7$ & $-1.2$ & $-1.0$ \\
\bottomrule
\end{tabular}

\caption{\textbf{Adaptation and retention of rank-32 specialists} (Direct). Validation-loss reduction on the training domain measures adaptation; OOD change (shaded) is the mean score change from the base model on the four benchmarks outside the training domain.}
\label{tab:brief}
\end{table}

\begin{figure}[t]
\centering
\includegraphics[width=\columnwidth]{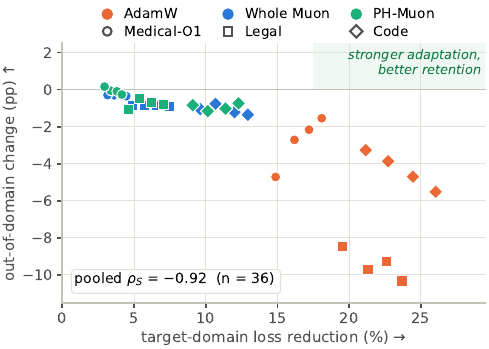}
\caption{\textbf{Adaptation versus retention for the 36 specialists} (3 domains $\times$ 3 optimizers $\times$ 4 ranks; Direct). x: validation-loss reduction as a percentage of the base model's loss. y: OOD change. The CoT correlation is $-0.94$ (Figure~\ref{fig:ws-acq-ret-both}). The shaded corner is illustrative, not a threshold.}
\label{fig:acq-ret-main}
\end{figure}

Figure~\ref{fig:acq-ret-main} extends this to all 36 specialists. Stronger adaptation is associated with larger OOD declines (Spearman $\rho=-0.92$ Direct, $-0.94$ CoT), and the two optimizer families occupy different regions: the Muon variants cluster at weak adaptation and near-zero forgetting, and AdamW at strong adaptation and clear forgetting. The association is strong within each Muon variant ($p<0.01$, permutation test) but statistically inconclusive within AdamW, so part of the pooled correlation reflects differences between optimizers (Appendix~\ref{app:optimizer-rank}). PH-Muon behaves like Whole Muon: their scores differ by less than 1.7\pp{} in 271 of 280 matched comparisons. Excluding closed-book BoolQ leaves the pooled correlations unchanged (Appendix~\ref{app:boolq}).

\begin{finding}{Better retention may reflect weaker adaptation.}
Under a shared training configuration, the Muon variants preserve more existing capabilities but also learn much less. Whether their advantage survives at matched adaptation strength remains open.
\end{finding}

\subsection{How Do the Optimizers Change the Model?}
\label{sec:geometry}

\begin{figure}[t]
\centering
\includegraphics[width=\columnwidth]{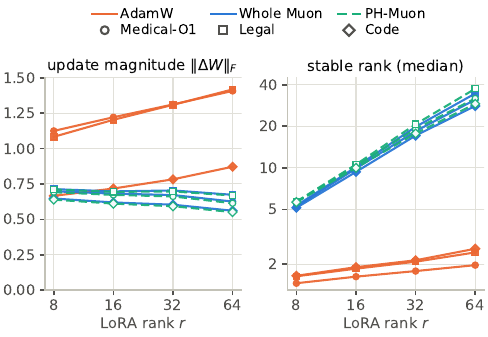}
\caption{\textbf{Final update geometry of the 36 specialists.} Left: Frobenius norm of $\Delta W$ pooled over the 196 adapted modules. Right: median per-module stable rank (log scale). Full per-domain panels: Figure~\ref{fig:geometry-main}.}
\label{fig:ws-geometry}
\end{figure}

To see why adaptation differs, we examine the final updates $\Delta W=BA$. AdamW takes larger steps (per-step norm $5.5$--$14.9\times10^{-3}$, against $3.8$--$4.1\times10^{-3}$ for both Muon variants), and its total update grows with rank while staying concentrated: its median stable rank, $\lVert\Delta W\rVert_F^2/\lVert\Delta W\rVert_2^2$, remains between 1.5 and 2.6. Muon's updates stay small but spread over more directions as capacity grows, with stable rank rising from 5.1 to 37.5 (Figure~\ref{fig:ws-geometry}).

These properties offer a plausible mechanism, since smaller and more distributed updates may disturb existing representations less. They do not explain retention on their own, however. AdamW's update grows with rank in both Medical and Code, yet its retention improves in one domain and worsens in the other. Muon's stable rank rises more than sevenfold across ranks while its retention barely changes. Orthogonalized steps also do not make successive task updates orthogonal: in sequential training, Muon's Legal update is more aligned with its earlier Medical update than AdamW's (cosine 0.15--0.24 against about 0.01; Appendix~\ref{app:geometry}).

\subsection{Retention Is Not Specialization}
\label{sec:sequential}

Retention alone matters little if the model cannot learn the next domain. We therefore train one adapter sequentially on Medical, Legal and Code and compare it with a Code-only specialist (Table~\ref{tab:seq-main}). After the Code stage, both Muon variants keep more general performance than AdamW at every rank and in both prompting modes, by 1.9--7.7\pp{} (Figure~\ref{fig:sequential}). They fail at the new task, however. At rank 32, their Code pass rate drops by about 15\pp{}, against at most 1\pp{} for their Code-only counterparts, and about one-fifth of their direct outputs no longer parse. The sequential AdamW adapter, by contrast, slightly outperforms its Code-only counterpart on Code. All sequential adapters reach a lower final Code validation loss than Code-only training, but they also start the stage lower (0.337--0.357 against 0.386), so lower loss does not indicate better learning here.

\begin{table}[t]
\centering
\small
\setlength{\tabcolsep}{2.6pt}
\renewcommand{\arraystretch}{1.1}
\begin{tabular}{@{}l ccc ccc@{}}
\toprule
 & \multicolumn{3}{c}{\cellcolor{cyan!10}\textbf{Code only}} & \multicolumn{3}{c}{\cellcolor{cyan!10}\textbf{Med $\to$ Legal $\to$ Code}} \\
\cmidrule(lr){2-4}\cmidrule(lr){5-7}
 & Loss & Code & General & Loss & Code & General \\
\textbf{Optimizer} & $\downarrow$ & $\Delta\uparrow$ & $\Delta\uparrow$ & $\downarrow$ & $\Delta\uparrow$ & $\Delta\uparrow$ \\
\midrule
AdamW & 0.292 & \cellcolor{HeatNeg!12}$-$3.9 & \cellcolor{HeatNeg!13}$-$4.2 & 0.286 & \cellcolor{HeatNeg!7}$-$2.3 & \cellcolor{HeatNeg!44}$-$14.6 \\
Whole Muon & 0.339 & $-$1.0 & \cellcolor{HeatNeg!6}$-$2.1 & 0.316 & \cellcolor{HeatNeg!45}$-$15.3 & \cellcolor{HeatNeg!29}$-$9.7 \\
PH-Muon & 0.342 & $-$0.5 & $-$1.7 & 0.318 & \cellcolor{HeatNeg!45}$-$15.1 & \cellcolor{HeatNeg!27}$-$9.1 \\
\bottomrule
\end{tabular}

\caption{\textbf{Code-only versus sequential adaptation at rank 32} (Direct). Loss: final Code validation loss. Code $\Delta$: change in KodCode pass rate; General $\Delta$: mean change on Commonsense and MATH-500 (pp vs.\ base).}
\label{tab:seq-main}
\end{table}

\paragraph{Response-format interference.}
Some of the measured forgetting is not lost knowledge. After Medical and Legal training, the rank-32 AdamW adapter loses 26.9\pp{} on KodCode. A score decomposition attributes 24.0\pp{} of this to extraction failures: the adapter often wraps its code in reserved-token markers, so the scorer cannot parse it (Appendix~\ref{app:format}). Both training sets carry structured response patterns, and whether the unparseable solutions would pass after reformatting is unverified. Benchmark declines can therefore overstate forgetting, and reporting extraction rates alongside accuracy helps separate format changes from capability loss.

\begin{finding}{Preserving existing capabilities does not guarantee successful specialization.}
An optimizer that keeps more general performance across stages can still fail to acquire the newest domain. Continual learning should be judged on both retention and acquisition, with care to separate response-format failures from lost capability.
\end{finding}

\subsection{Sequential Training versus Adapter Merging}
\label{sec:merging}

\begin{figure}[t]
\centering
\includegraphics[width=\columnwidth]{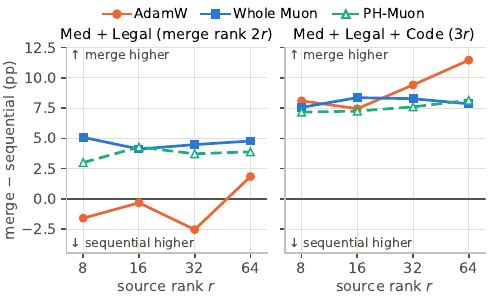}
\caption{\textbf{Merge minus sequential general change} (Direct; pp). Above zero, the merge preserves more. Rank-32 scores for both prompting modes: Table~\ref{tab:merge}.}
\label{fig:merge}
\end{figure}

Since sequential training degrades general performance under every optimizer, we test whether learning domains independently and merging them avoids this. Merging all three specialists preserves more general performance than sequential training in all 24 comparisons (three optimizers, four ranks, two prompting modes), by 6.1--11.5\pp{} (Figure~\ref{fig:merge}). At rank 32 (Direct), for example, Whole Muon loses 9.7\pp{} after sequential training but only 1.4\pp{} after merging. The benefit is less consistent for Medical and Legal alone: both Muon variants gain, but AdamW is sometimes better sequentially and also reaches higher LegalBench scores in that setting. Merged adapters have rank $2r$ or $3r$, which may contribute to their advantage.

\begin{finding}{How domains are incorporated matters alongside optimizer choice.}
Independent training followed by merging preserved general performance better than sequential training for every optimizer in the three-domain setting, but not uniformly with two domains.
\end{finding}

\section{Discussion and Limitations}
\label{sec:discussion}

Our results do not yet separate the two explanations. Under a shared learning rate, the Muon variants' retention advantage coincides with much weaker adaptation, so it cannot be credited to better preservation alone. Optimizer comparisons therefore depend on how strongly each model is trained, and retention reported without adaptation strength can mislead. The same caution applies to evaluation: benchmark declines mix lost capability with changed response formats, and validation loss can fall while task performance collapses.

\paragraph{Limitations.}
We use one training seed and one shared learning rate; our intervals cover evaluation uncertainty only, and we have not tested the optimizers at matched adaptation strength. We study one 3B model, one domain order and two merge sizes, and merged adapters have a higher final rank than sequential ones. BoolQ is evaluated without passages; excluding it leaves our conclusions unchanged (Appendix~\ref{app:boolq}). MedMCQA measures transfer rather than in-domain skill, the benchmarks behind OOD change vary as domains are added, and some evaluations ran on different GPU hardware.

\section{Conclusion}
\label{sec:conclusion}

We asked whether Muon forgets less because it preserves existing capabilities or because it adapts less. Under a shared training configuration, the Muon variants retain more but learn much less, and adaptation strength and forgetting are strongly linked. Their smaller, more distributed updates do not by themselves explain retention, and better retention across sequential stages coincided with failure on the newest domain. Merging independently trained adapters preserved general performance better than sequential training in our three-domain setting. The open question is whether Muon keeps its retention advantage when trained to the same adaptation strength as AdamW; answering it requires matched-adaptation comparisons that measure both acquired and preserved capabilities.

\label{end:main-content}

\ifincludeaidisclosure
\section*{AI Use Statement}
Generative AI tools were used only to assist in writing and preparing this manuscript, including editing the text,
formatting it in \LaTeX{}, and drawing figures and tables from the authors' existing results. They were not used to
design or run the experiments or to produce the results. The authors reviewed all content and take full
responsibility for it.
\fi

\bibliography{references}
\bibliographystyle{icml2027}

\newpage
\appendix
\onecolumn
\AppendixSetup
\section*{Supplementary Material}
\label{sec:appendix}

Appendices A--E give supporting analyses and the complete data and evaluation protocol; Appendices F--H give the
detailed methodology, full-size figures and additional results summarized in the main text.

\begin{itemize}[nosep]
    \item \hyperref[app:optimizer-rank]{A\quad Optimizer and Rank Comparisons}
    \item \hyperref[app:format]{B\quad Response Format and Scoring}
    \item \hyperref[app:strategies]{C\quad Sequential Training and Merging}
    \item \hyperref[app:geometry]{D\quad Update Geometry}
    \item \hyperref[app:data-eval]{E\quad Datasets and Evaluation Protocol}
    \item \hyperref[sec:methodology]{F\quad Methodology}
    \item \hyperref[app:ws-figures]{G\quad Additional Figures}
    \item \hyperref[app:ws-results]{H\quad Additional Results}
\end{itemize}

\FloatBarrier
\section{Optimizer and Rank Comparisons}
\label{app:optimizer-rank}

\begin{figure}[!htbp]
\centering
\includegraphics[width=0.86\linewidth]{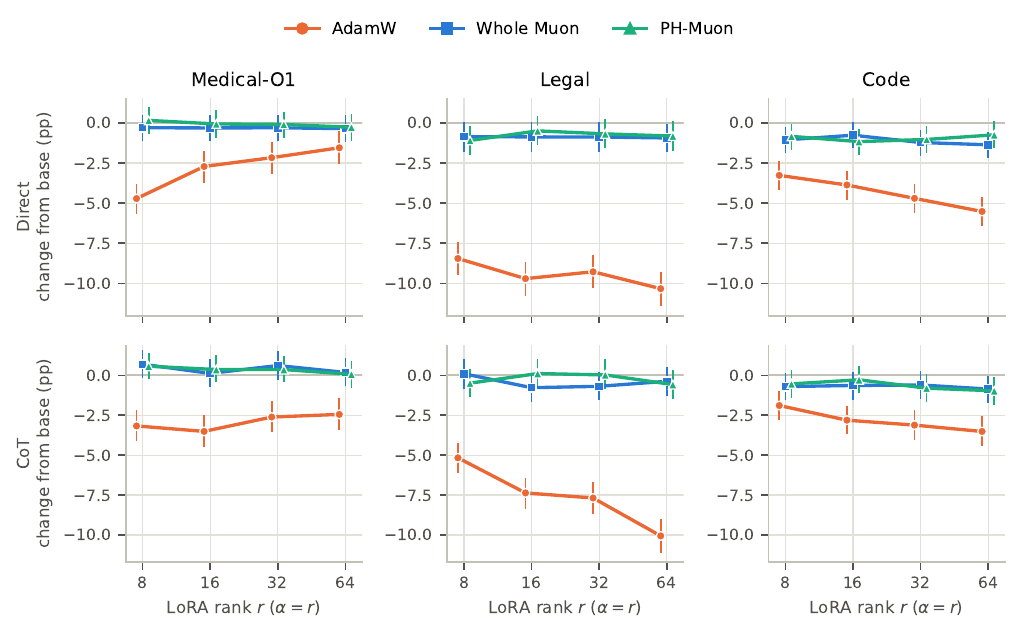}
\caption{\textbf{Retention across LoRA rank for the specialists.} Out-of-domain change, i.e.\ mean score change
from base (pp) on the four benchmarks of untrained domains; zero is the base-model score. Direct (top) and CoT
(bottom), ranks 8--64 ($\alpha=r$). Error bars: paired bootstrap 95\% CIs (evaluation uncertainty only; one
training seed). Markers are offset horizontally for legibility.}
\label{fig:rank-sweep}
\end{figure}

\begin{figure}[!htbp]
\centering
\includegraphics[width=0.86\linewidth]{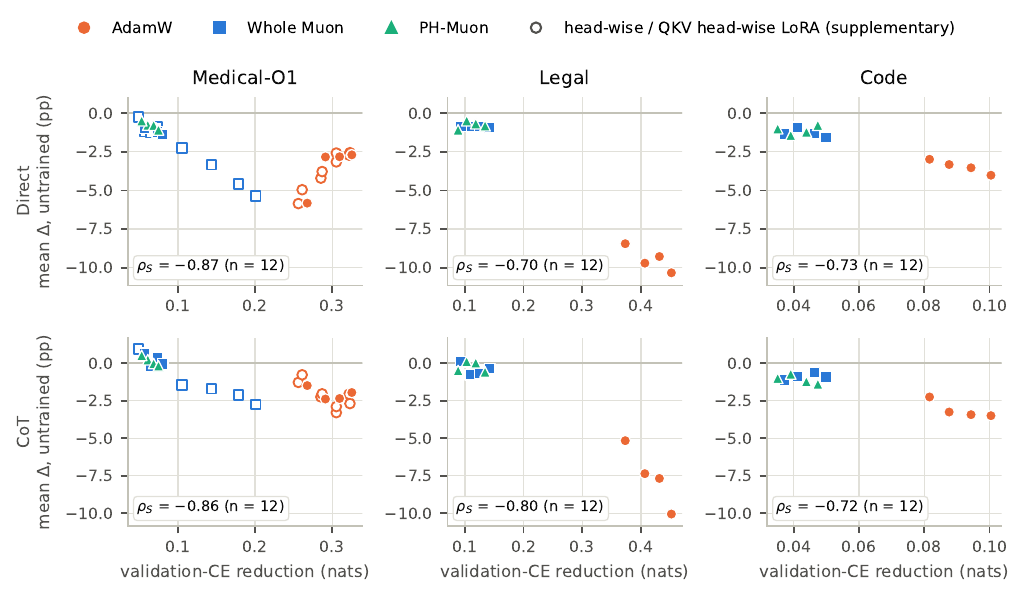}
\caption{\textbf{Robustness check without LegalBench.} Each marker is one adapter: x, validation-loss reduction on
its training domain (nats); y, mean score change from the base model (pp) on untrained benchmarks other than
LegalBench, which the supplementary adapters lack (Medical-O1: KodCode, Commonsense, MATH-500; Legal: MedMCQA,
KodCode, Commonsense, MATH-500; Code: MedMCQA, Commonsense, MATH-500). Filled markers: the 36 main specialists,
with within-domain Spearman $\rho_S$ (n = 12). Hollow markers: 16 supplementary head-wise LoRA adapters
(Medical-O1 only). One training seed per adapter.}
\label{fig:acq-ret}
\end{figure}

\paragraph{Correlation details.}
With the out-of-domain change used in Figure~\ref{fig:acq-ret-main} (LegalBench included), the pooled Spearman
correlation over the 36 main specialists is $-0.92$ (Direct) and $-0.94$ (CoT). Within each optimizer
($n=12$), it is $-0.48$ and $-0.32$ for AdamW, $-0.89$ and $-0.79$ for Whole Muon, and $-0.76$ and $-0.90$
for PH-Muon, so the pooled values partly reflect differences between optimizers. Excluding LegalBench
(Figure~\ref{fig:acq-ret}), the pooled correlation is $-0.79$ and $-0.94$; adding the 16 supplementary adapters
(52 in total) gives $-0.76$ and $-0.92$. Within-optimizer associations were assessed using two-sided permutation
tests with 100,000 permutations over the 12 specialists per optimizer. The negative association was statistically
significant for both Muon variants ($p<0.01$) but inconclusive for AdamW ($p\geq0.11$). These tests describe
associations across the evaluated configurations and do not capture variation across training seeds.

\paragraph{PH-Muon versus Whole Muon.}
Across 280 matched benchmark comparisons (seven conditions, four ranks, two prompting modes and five benchmarks),
Whole Muon and PH-Muon differ by less than 1.7\,pp in 271 cases. We use 1.7\,pp as a descriptive reference for the
magnitude of these differences. For context, the median half-width of the paired 95\% confidence intervals across
the 840 benchmark score changes is 1.73\,pp. Differences are calculated as PH-Muon minus Whole Muon. The mean difference is $+0.15$\,pp, and paired intervals lie above
zero in 17 comparisons and below zero in 9. This comparison does not establish statistical equivalence between
the optimizers.

\begin{table}[!htbp]
\centering
\small
\textit{Compare optimizers within each condition. The set of untrained benchmarks changes when a domain is added.}\par
\vspace{4pt}
\setlength{\tabcolsep}{5pt}
\begin{adjustbox}{max width=\linewidth}
\begin{tabular}{ll cccc cccc}
\toprule
 & & \multicolumn{4}{c}{\cellcolor{cyan!10}\textbf{Direct}, source rank $r$} & \multicolumn{4}{c}{\cellcolor{cyan!10}\textbf{CoT}, source rank $r$} \\
\cmidrule(lr){3-6}\cmidrule(lr){7-10}
\textbf{Condition} & \textbf{Optimizer} & 8 & 16 & 32 & 64 & 8 & 16 & 32 & 64 \\
\midrule
\multirow{3}{*}{Base$\to$Medical} & AdamW & \cellcolor{HeatNeg!14}$-$4.7 & \cellcolor{HeatNeg!8}$-$2.7 & \cellcolor{HeatNeg!7}$-$2.2 & $-$1.5 & \cellcolor{HeatNeg!10}$-$3.2 & \cellcolor{HeatNeg!10}$-$3.5 & \cellcolor{HeatNeg!8}$-$2.6 & \cellcolor{HeatNeg!7}$-$2.4 \\
 & Whole Muon & $-$0.3 & $-$0.3 & $-$0.3 & $-$0.4 & +0.7 & +0.1 & +0.6 & +0.2 \\
 & PH-Muon & +0.2 & $-$0.1 & $-$0.1 & $-$0.3 & +0.6 & +0.4 & +0.4 & +0.1 \\
\midrule
\multirow{3}{*}{Base$\to$Legal} & AdamW & \cellcolor{HeatNeg!25}$-$8.4 & \cellcolor{HeatNeg!29}$-$9.7 & \cellcolor{HeatNeg!28}$-$9.3 & \cellcolor{HeatNeg!31}$-$10.3 & \cellcolor{HeatNeg!16}$-$5.2 & \cellcolor{HeatNeg!22}$-$7.4 & \cellcolor{HeatNeg!23}$-$7.7 & \cellcolor{HeatNeg!30}$-$10.1 \\
 & Whole Muon & $-$0.8 & $-$0.9 & $-$0.9 & $-$0.9 & +0.1 & $-$0.8 & $-$0.7 & $-$0.4 \\
 & PH-Muon & $-$1.1 & $-$0.5 & $-$0.7 & $-$0.8 & $-$0.5 & +0.1 & 0.0 & $-$0.6 \\
\midrule
\multirow{3}{*}{Base$\to$Code} & AdamW & \cellcolor{HeatNeg!10}$-$3.3 & \cellcolor{HeatNeg!12}$-$3.9 & \cellcolor{HeatNeg!14}$-$4.7 & \cellcolor{HeatNeg!16}$-$5.5 & \cellcolor{HeatNeg!6}$-$1.9 & \cellcolor{HeatNeg!8}$-$2.8 & \cellcolor{HeatNeg!9}$-$3.1 & \cellcolor{HeatNeg!10}$-$3.5 \\
 & Whole Muon & $-$1.1 & $-$0.8 & $-$1.2 & $-$1.4 & $-$0.7 & $-$0.6 & $-$0.6 & $-$0.9 \\
 & PH-Muon & $-$0.8 & $-$1.2 & $-$1.0 & $-$0.7 & $-$0.5 & $-$0.3 & $-$0.8 & $-$1.0 \\
\midrule
\multirow{3}{*}{Med$\to$Legal (seq.)} & AdamW & \cellcolor{HeatNeg!34}$-$11.4 & \cellcolor{HeatNeg!41}$-$13.7 & \cellcolor{HeatNeg!37}$-$12.2 & \cellcolor{HeatNeg!44}$-$14.7 & \cellcolor{HeatNeg!36}$-$12.0 & \cellcolor{HeatNeg!38}$-$12.8 & \cellcolor{HeatNeg!37}$-$12.2 & \cellcolor{HeatNeg!45}$-$15.3 \\
 & Whole Muon & \cellcolor{HeatNeg!20}$-$6.8 & \cellcolor{HeatNeg!18}$-$6.0 & \cellcolor{HeatNeg!20}$-$6.5 & \cellcolor{HeatNeg!21}$-$7.1 & \cellcolor{HeatNeg!10}$-$3.5 & \cellcolor{HeatNeg!8}$-$2.7 & \cellcolor{HeatNeg!10}$-$3.5 & \cellcolor{HeatNeg!10}$-$3.5 \\
 & PH-Muon & \cellcolor{HeatNeg!15}$-$5.0 & \cellcolor{HeatNeg!17}$-$5.7 & \cellcolor{HeatNeg!16}$-$5.5 & \cellcolor{HeatNeg!20}$-$6.8 & \cellcolor{HeatNeg!7}$-$2.4 & \cellcolor{HeatNeg!9}$-$3.0 & \cellcolor{HeatNeg!9}$-$2.9 & \cellcolor{HeatNeg!9}$-$3.1 \\
\midrule
\multirow{3}{*}{Med$\to$Legal$\to$Code (seq.)} & AdamW & \cellcolor{HeatNeg!37}$-$12.4 & \cellcolor{HeatNeg!38}$-$12.5 & \cellcolor{HeatNeg!44}$-$14.6 & \cellcolor{HeatNeg!45}$-$16.9 & \cellcolor{HeatNeg!33}$-$10.9 & \cellcolor{HeatNeg!28}$-$9.4 & \cellcolor{HeatNeg!31}$-$10.5 & \cellcolor{HeatNeg!36}$-$12.1 \\
 & Whole Muon & \cellcolor{HeatNeg!26}$-$8.8 & \cellcolor{HeatNeg!28}$-$9.5 & \cellcolor{HeatNeg!29}$-$9.7 & \cellcolor{HeatNeg!29}$-$9.7 & \cellcolor{HeatNeg!20}$-$6.5 & \cellcolor{HeatNeg!22}$-$7.5 & \cellcolor{HeatNeg!22}$-$7.4 & \cellcolor{HeatNeg!23}$-$7.8 \\
 & PH-Muon & \cellcolor{HeatNeg!25}$-$8.3 & \cellcolor{HeatNeg!26}$-$8.7 & \cellcolor{HeatNeg!27}$-$9.1 & \cellcolor{HeatNeg!28}$-$9.2 & \cellcolor{HeatNeg!20}$-$6.5 & \cellcolor{HeatNeg!20}$-$6.8 & \cellcolor{HeatNeg!20}$-$6.8 & \cellcolor{HeatNeg!25}$-$8.2 \\
\midrule
\multirow{3}{*}{Med+Legal (additive)} & AdamW & \cellcolor{HeatNeg!22}$-$7.3 & \cellcolor{HeatNeg!27}$-$8.9 & \cellcolor{HeatNeg!29}$-$9.6 & \cellcolor{HeatNeg!28}$-$9.5 & \cellcolor{HeatNeg!12}$-$3.9 & \cellcolor{HeatNeg!15}$-$5.1 & \cellcolor{HeatNeg!13}$-$4.4 & \cellcolor{HeatNeg!16}$-$5.3 \\
 & Whole Muon & $-$0.5 & $-$0.8 & $-$0.9 & $-$0.9 & +0.3 & +0.2 & $-$0.2 & +0.1 \\
 & PH-Muon & $-$0.5 & $-$0.5 & $-$1.1 & $-$1.4 & +0.2 & +0.9 & +0.8 & +0.4 \\
\midrule
\multirow{3}{*}{Med+Legal+Code (additive)} & AdamW & \cellcolor{HeatNeg!13}$-$4.3 & \cellcolor{HeatNeg!15}$-$5.0 & \cellcolor{HeatNeg!16}$-$5.2 & \cellcolor{HeatNeg!16}$-$5.5 & \cellcolor{HeatNeg!12}$-$4.0 & \cellcolor{HeatNeg!10}$-$3.3 & \cellcolor{HeatNeg!12}$-$4.0 & \cellcolor{HeatNeg!16}$-$5.2 \\
 & Whole Muon & $-$1.2 & $-$1.1 & $-$1.4 & \cellcolor{HeatNeg!6}$-$1.9 & +0.6 & 0.0 & $-$0.2 & +0.7 \\
 & PH-Muon & $-$1.2 & $-$1.5 & $-$1.5 & $-$1.1 & $-$0.1 & $-$0.1 & $-$0.3 & $-$1.0 \\
\bottomrule
\end{tabular}

\end{adjustbox}
\caption{\textbf{Retention for all 84 main configurations.} Out-of-domain change: mean score change from the
base model (pp) over the benchmarks of domains the adapter was never trained on. For the specialists, the four
other-domain benchmarks (Medical-O1: LegalBench, KodCode, Commonsense, MATH-500; Legal: MedMCQA, KodCode,
Commonsense, MATH-500; Code: MedMCQA, LegalBench, Commonsense, MATH-500); for Med$\to$Legal and Med+Legal:
KodCode, Commonsense, MATH-500; for the three-domain conditions: Commonsense, MATH-500. Ranks are source ranks
(merged adapters have rank $2r$ or $3r$). Mean of three evaluation seeds; one training seed. Shading: red for a
drop, green for a gain; darker means larger.}
\label{tab:all84}
\end{table}

\begin{findingx}{A1}{Greater adapter capacity does not consistently improve retention.}
Increasing LoRA rank can either improve or worsen retention depending on the training domain: AdamW retains more
at higher rank after Medical-O1 training and less after Code training, while the Muon variants remain close to base
at every rank (Figure~\ref{fig:rank-sweep}).
\end{findingx}

\FloatBarrier
\section{Response Format and Scoring}
\label{app:format}

Per evaluation seed, the score change splits exactly into an extraction and a correctness component,
$\Delta s = (e_A-e_B)\,c_A + (c_A-c_B)\,e_B$, where $e$ is the share of outputs the scorer can extract
(Code: free of syntax errors), $c$ is the accuracy among extractable outputs, and $B$, $A$ denote the base model
and the adapter. Table~\ref{tab:format} reports the mean over three evaluation seeds, so components may differ
from the total by 0.1\,pp after rounding.

\begin{table}[!htbp]
\centering
\small
\setlength{\tabcolsep}{4pt}
\begin{adjustbox}{max width=\linewidth}
\begin{tabular}{ll ccc cc c}
\toprule
 & & \multicolumn{3}{c}{\cellcolor{cyan!10}\textbf{Score change vs.\ base (pp)}} & \multicolumn{2}{c}{\textbf{Base $\to$ adapter (\%)}} & \\
\cmidrule(lr){3-5}\cmidrule(lr){6-7}
\textbf{Benchmark} & \textbf{Adapter ($r=32$)} & Total & Extraction & Correctness & Score & Extractable & \textbf{Marker rate} \\
\midrule
KodCode & Med$\to$Legal, AdamW & \cellcolor{HeatNeg!45}\textbf{$-$26.9} & \cellcolor{HeatNeg!45}$-$24.0 & \cellcolor{HeatNeg!9}$-$3.0 & 40.4 $\to$ 13.4 & 97.8 $\to$ 35.1 & 78.7\% \\
MedMCQA & Base$\to$Medical, AdamW & \cellcolor{HeatNeg!15}\textbf{$-$4.9} & 0.0 & \cellcolor{HeatNeg!14}$-$4.8 & 54.8 $\to$ 50.0 & 99.7 $\to$ 99.7 & 98.8\% \\
\bottomrule
\end{tabular}

\end{adjustbox}

\vspace{8pt}
\begin{minipage}[t]{0.49\linewidth}
\footnotesize\textbf{(a) Extraction failure} (KodCode, Med$\to$Legal AdamW). The adapter wraps a plausible
solution in reserved tokens:
\begin{Verbatim}[frame=single, rulecolor=\color{FrameGray}, fontsize=\scriptsize]
<|reserved_special_token_101|>def non_repeating_element(
    ...
</|reserved_special_token_101|>
\end{Verbatim}
Scorer: \texttt{SyntaxError: invalid syntax (line 1)}.
\end{minipage}\hfill
\begin{minipage}[t]{0.49\linewidth}
\footnotesize\textbf{(b) Wrong answer} (MedMCQA, Base$\to$Medical AdamW). Both outputs are parsed; the
adapter's answer changes (key: B):
\begin{Verbatim}[frame=single, rulecolor=\color{FrameGray}, fontsize=\scriptsize]
Base:     Final answer: B
Adapter:  ## Thinking ...
          Final answer: A
\end{Verbatim}
\end{minipage}
\caption{\textbf{Extraction failure versus answer correctness (rank 32, Direct).} Marker rate: share of outputs containing the training-format marker (KodCode: a
\texttt{<|reserved\_special\_token\_N|>} string; MedMCQA: the Medical-O1 \texttt{\#\# Thinking} header).
Excerpts are verbatim except where marked ``\ldots''. One training seed per adapter.}
\label{tab:format}
\end{table}

Our training targets retain the structured response patterns of the released Medical-O1 and Domaino1s data, including the Domaino1s reasoning tags (Appendix~\ref{app:data-eval}). These examples suggest that the format of supervision can influence model behavior beyond the training domain.
Reporting extraction success alongside task accuracy can help distinguish formatting failures from incorrect answers.

\FloatBarrier
\section{Sequential Training and Merging}
\label{app:strategies}

Figure~\ref{fig:sequential} shows the general score change across sequential stages. This section gives the
rank-32 execution results behind Table~\ref{tab:seq-main} and the matched merge comparisons behind main
Figure~\ref{fig:merge}. Under CoT prompting, the general score change of the Code-only specialists is $-3.7$\,pp
(AdamW), $-0.4$\,pp (Whole Muon) and $-0.9$\,pp (PH-Muon); the Direct values appear in Table~\ref{tab:seq-main}.

\begin{table}[!htbp]
\centering
\small
\setlength{\tabcolsep}{5pt}
\begin{adjustbox}{max width=\linewidth}
\begin{tabular}{ll cc cc c}
\toprule
 & & \multicolumn{2}{c}{\cellcolor{cyan!10}\textbf{Code val.\ loss}} & \multicolumn{2}{c}{\cellcolor{cyan!10}\textbf{KodCode $\Delta$ (pp)}} & \cellcolor{cyan!10}\textbf{Syntax err.} \\
\cmidrule(lr){3-4}\cmidrule(lr){5-6}\cmidrule(lr){7-7}
\textbf{Optimizer} & \textbf{Adapter} & start & final & Direct & CoT & Direct (\%) \\
\midrule
AdamW & Base$\to$Code & 0.386 & 0.292 & \cellcolor{HeatNeg!12}$-$3.9 & \cellcolor{HeatNeg!10}$-$3.5 & 2.4 \\
 & Med$\to$Legal$\to$Code & 0.337 & 0.286 & \cellcolor{HeatNeg!7}$-$2.3 & $-$0.1 & 3.4 \\
\midrule
Whole Muon & Base$\to$Code & 0.386 & 0.339 & $-$1.0 & $-$0.4 & 2.5 \\
 & Med$\to$Legal$\to$Code & 0.355 & 0.316 & \cellcolor{HeatNeg!45}$-$15.3 & \cellcolor{HeatNeg!25}$-$8.4 & \cellcolor{HeatNeg!42}19.8 \\
\midrule
PH-Muon & Base$\to$Code & 0.386 & 0.342 & $-$0.5 & +0.6 & 2.1 \\
 & Med$\to$Legal$\to$Code & 0.357 & 0.318 & \cellcolor{HeatNeg!45}$-$15.1 & \cellcolor{HeatNeg!25}$-$8.2 & \cellcolor{HeatNeg!43}20.3 \\
\bottomrule
\end{tabular}

\end{adjustbox}
\caption{\textbf{Code: independent specialist vs.\ final sequential adapter (rank 32).} Code validation loss at
the start and end of the Code training stage (the start of Base$\to$Code is the Base model; the start of
Med$\to$Legal$\to$Code is the Med$\to$Legal adapter). KodCode $\Delta$: change in unit-test pass rate vs.\ the
base model (pp), Direct and CoT. Syntax errors: share of Direct outputs that do not parse (Base 2.2\%). Mean
of three evaluation seeds; one training seed. Shading: red for a drop or a high syntax-error share.}
\label{tab:seq-code}
\end{table}

\begin{table}[!htbp]
\centering
\small
\setlength{\tabcolsep}{4pt}
\begin{adjustbox}{max width=\linewidth}
\begin{tabular}{ll >{\columncolor{gray!10}}c >{\columncolor{gray!10}}c ccc}
\toprule
 & & \multicolumn{2}{c}{\cellcolor{gray!10}\textbf{General score}} & \multicolumn{3}{c}{\cellcolor{cyan!10}\textbf{Domain-specific benchmarks: change vs.\ base (pp)}} \\
\cmidrule(lr){3-4}\cmidrule(lr){5-7}
\textbf{Optimizer} & \textbf{Adapter (final LoRA rank)} & change (pp) & merge$-$seq. & MedMCQA & LegalBench & KodCode$^\dagger$ \\
\midrule
\multicolumn{7}{c}{\textit{(a) Direct}} \\
AdamW & Med$\to$Legal, sequential ($r=32$) & \cellcolor{HeatNeg!14}$-$4.8 &  & \cellcolor{HeatNeg!11}$-$3.6 & \cellcolor{HeatPos!23}+7.8 & \cellcolor{HeatNeg!45}$-$26.9 \\
 & Med+Legal, additive ($2r=64$) & \cellcolor{HeatNeg!22}$-$7.3 & \textcolor{LossText}{\textbf{$-$2.5}} & \cellcolor{HeatNeg!35}$-$11.6 & \cellcolor{HeatNeg!15}$-$4.9 & \cellcolor{HeatNeg!43}$-$14.2 \\
\cmidrule(l){2-7}
 & Med$\to$Legal$\to$Code, sequential ($r=32$) & \cellcolor{HeatNeg!44}$-$14.6 &  & \cellcolor{HeatNeg!37}$-$12.2 & \cellcolor{HeatPos!10}+3.4 & \cellcolor{HeatNeg!7}$-$2.3 \\
 & Med+Legal+Code, additive ($3r=96$) & \cellcolor{HeatNeg!16}$-$5.2 & \textcolor{GainText}{\textbf{+9.4}} & \cellcolor{HeatNeg!14}$-$4.8 & $-$0.4 & \cellcolor{HeatNeg!20}$-$6.7 \\
\midrule
Whole Muon & Med$\to$Legal, sequential ($r=32$) & \cellcolor{HeatNeg!17}$-$5.7 &  & \cellcolor{HeatNeg!7}$-$2.3 & +0.1 & \cellcolor{HeatNeg!25}$-$8.2 \\
 & Med+Legal, additive ($2r=64$) & $-$1.2 & \textcolor{GainText}{\textbf{+4.5}} & $-$1.0 & \cellcolor{HeatPos!6}+2.1 & $-$0.4 \\
\cmidrule(l){2-7}
 & Med$\to$Legal$\to$Code, sequential ($r=32$) & \cellcolor{HeatNeg!29}$-$9.7 &  & \cellcolor{HeatNeg!25}$-$8.2 & \cellcolor{HeatNeg!10}$-$3.2 & \cellcolor{HeatNeg!45}$-$15.3 \\
 & Med+Legal+Code, additive ($3r=96$) & $-$1.4 & \textcolor{GainText}{\textbf{+8.3}} & +0.7 & +1.3 & $-$0.3 \\
\midrule
PH-Muon & Med$\to$Legal, sequential ($r=32$) & \cellcolor{HeatNeg!16}$-$5.4 &  & \cellcolor{HeatNeg!7}$-$2.3 & +0.7 & \cellcolor{HeatNeg!17}$-$5.6 \\
 & Med+Legal, additive ($2r=64$) & $-$1.7 & \textcolor{GainText}{\textbf{+3.7}} & $-$0.7 & +1.2 & +0.1 \\
\cmidrule(l){2-7}
 & Med$\to$Legal$\to$Code, sequential ($r=32$) & \cellcolor{HeatNeg!27}$-$9.1 &  & \cellcolor{HeatNeg!20}$-$6.5 & \cellcolor{HeatNeg!8}$-$2.8 & \cellcolor{HeatNeg!45}$-$15.1 \\
 & Med+Legal+Code, additive ($3r=96$) & $-$1.5 & \textcolor{GainText}{\textbf{+7.6}} & $-$0.9 & +0.6 & $-$0.2 \\
\midrule
\multicolumn{7}{c}{\textit{(b) CoT}} \\
AdamW & Med$\to$Legal, sequential ($r=32$) & \cellcolor{HeatNeg!16}$-$5.2 &  & \cellcolor{HeatNeg!19}$-$6.4 & \cellcolor{HeatPos!7}+2.3 & \cellcolor{HeatNeg!45}$-$26.4 \\
 & Med+Legal, additive ($2r=64$) & \cellcolor{HeatNeg!9}$-$3.0 & \textcolor{GainText}{\textbf{+2.2}} & \cellcolor{HeatNeg!16}$-$5.2 & +0.3 & \cellcolor{HeatNeg!22}$-$7.2 \\
\cmidrule(l){2-7}
 & Med$\to$Legal$\to$Code, sequential ($r=32$) & \cellcolor{HeatNeg!31}$-$10.5 &  & \cellcolor{HeatNeg!30}$-$9.9 & +0.1 & $-$0.1 \\
 & Med+Legal+Code, additive ($3r=96$) & \cellcolor{HeatNeg!12}$-$4.0 & \textcolor{GainText}{\textbf{+6.6}} & \cellcolor{HeatNeg!8}$-$2.7 & +1.3 & \cellcolor{HeatNeg!8}$-$2.7 \\
\midrule
Whole Muon & Med$\to$Legal, sequential ($r=32$) & \cellcolor{HeatNeg!15}$-$5.1 &  & \cellcolor{HeatNeg!8}$-$2.6 & +0.2 & $-$0.3 \\
 & Med+Legal, additive ($2r=64$) & $-$0.9 & \textcolor{GainText}{\textbf{+4.2}} & $-$1.1 & +1.0 & +1.3 \\
\cmidrule(l){2-7}
 & Med$\to$Legal$\to$Code, sequential ($r=32$) & \cellcolor{HeatNeg!22}$-$7.4 &  & \cellcolor{HeatNeg!16}$-$5.5 & $-$1.5 & \cellcolor{HeatNeg!25}$-$8.4 \\
 & Med+Legal+Code, additive ($3r=96$) & $-$0.2 & \textcolor{GainText}{\textbf{+7.2}} & \cellcolor{HeatNeg!7}$-$2.3 & +0.1 & +0.9 \\
\midrule
PH-Muon & Med$\to$Legal, sequential ($r=32$) & \cellcolor{HeatNeg!11}$-$3.8 &  & \cellcolor{HeatNeg!9}$-$3.1 & $-$0.2 & $-$1.1 \\
 & Med+Legal, additive ($2r=64$) & +0.8 & \textcolor{GainText}{\textbf{+4.6}} & \cellcolor{HeatNeg!8}$-$2.5 & +0.5 & +1.0 \\
\cmidrule(l){2-7}
 & Med$\to$Legal$\to$Code, sequential ($r=32$) & \cellcolor{HeatNeg!20}$-$6.8 &  & \cellcolor{HeatNeg!16}$-$5.3 & $-$1.4 & \cellcolor{HeatNeg!25}$-$8.2 \\
 & Med+Legal+Code, additive ($3r=96$) & $-$0.3 & \textcolor{GainText}{\textbf{+6.5}} & $-$1.3 & $-$0.4 & +0.4 \\
\bottomrule
\end{tabular}

\end{adjustbox}
\caption{\textbf{Matched sequential and additive-merge results at rank 32: (a) Direct, (b) CoT.} Each pair is
matched on optimizer, source rank ($r=32$), domains and prompt mode. General score change: mean change on
Commonsense and MATH-500; merge$-$seq.\ is \textcolor{GainText}{\textbf{green}} where the merge keeps more
general capability. Domain-specific benchmarks: change vs.\ the base model (pp).
$^\dagger$Code is unseen in all two-domain rows. Final LoRA rank is $r$ for sequential adapters and $2r$/$3r$
for the merges. Mean of three evaluation seeds; one training seed per specialist. Shading: red for a drop,
green for a gain.}
\label{tab:merge}
\end{table}

\begin{findingx}{C1}{Lower validation loss does not guarantee better task performance.}
Sequentially adapted models can become better at predicting domain-specific training responses while becoming less
reliable at performing the corresponding task. Evaluating continual learning therefore requires task-specific
measures alongside optimization metrics.
\end{findingx}

\FloatBarrier
\section{Update Geometry}
\label{app:geometry}

Figure~\ref{fig:geometry-main} shows the final update size and stable rank of the 36 specialists. This section
asks three questions about that geometry.

\subsection{Does update magnitude influence forgetting?}
\label{app:geo-magnitude}

\begin{table}[!htbp]
\centering
\begin{minipage}[c]{0.47\linewidth}
\centering
\small
\begin{adjustbox}{max width=\linewidth}
\begin{tabular}{ll cccc}
\toprule
 & & \multicolumn{4}{c}{\cellcolor{cyan!10}\textbf{LoRA rank}} \\
\cmidrule(lr){3-6}
\textbf{Domain} & \textbf{Optimizer} & $r=8$ & $r=16$ & $r=32$ & $r=64$ \\
\midrule
\multirow{3}{*}{Medical-O1} & AdamW & 10.5 & 10.6 & 11.7 & 14.9 \\
 & Whole Muon & 3.9 & 3.9 & 4.0 & 3.9 \\
 & PH-Muon & 3.9 & 3.9 & 4.0 & 3.9 \\
\midrule
\multirow{3}{*}{Legal} & AdamW & 9.6 & 10.9 & 11.9 & 14.6 \\
 & Whole Muon & 3.9 & 3.9 & 4.0 & 3.9 \\
 & PH-Muon & 3.9 & 3.9 & 4.0 & 3.9 \\
\midrule
\multirow{3}{*}{Code} & AdamW & 5.5 & 7.3 & 9.7 & 12.9 \\
 & Whole Muon & 3.9 & 3.8 & 3.9 & 4.1 \\
 & PH-Muon & 3.9 & 3.8 & 3.9 & 4.1 \\
\bottomrule
\end{tabular}

\end{adjustbox}
\end{minipage}\hfill
\begin{minipage}[c]{0.49\linewidth}
\caption{\textbf{Optimizer step norms by domain and rank.} Per-step update norm
$\lVert\theta_{t+1}-\theta_t\rVert_2$ over all trainable LoRA parameters ($\times10^{-3}$), median over the 20
logged diagnostic steps of each specialist run (every 25 steps and at checkpoints; the learning-rate schedule is
included). Same learning rate ($10^{-5}$) for all optimizers. Complements Figure~\ref{fig:geometry-main}, which
measures the accumulated final update.}
\label{tab:step-norms}
\end{minipage}
\end{table}

AdamW takes larger steps than the Muon variants in every setting, and its step size grows with rank, whereas the
Muon variants' stays close to $4\times10^{-3}$ (Table~\ref{tab:step-norms}). The accumulated final update follows
the same pattern (Figure~\ref{fig:geometry-main}, top): AdamW's $\lVert\Delta W\rVert_F$ grows with rank in every
domain (for example, 1.12$\to$1.41 on Medical-O1), while the Muon variants' shrinks slightly. Smaller updates may
perturb the pretrained model less, preserving its behavior but also limiting adaptation. Medical-O1 is a
counterexample: AdamW's update grows with rank there too, yet its retention improves with rank
(Figure~\ref{fig:rank-sweep}). Magnitude alone therefore cannot explain retention.

\subsection{Does stable rank influence capability retention?}
\label{app:geo-srank}

For an effective update $\Delta W$ with singular values $\sigma_1\ge\sigma_2\ge\dots$, the stable rank
\begin{equation}
\operatorname{srank}(\Delta W)=\frac{\lVert\Delta W\rVert_F^2}{\lVert\Delta W\rVert_2^2}=\frac{\sum_i\sigma_i^2}{\sigma_1^2}
\end{equation}
measures how concentrated the update's energy is along its strongest direction: it equals 1 when a single direction
carries all of it and grows as more directions contribute. We compute it per module and report the median over the
196 modules.

AdamW's median stable rank stays between 1.5 and 2.6 at every rank, so its updates remain concentrated on a few
directions even as capacity grows. For both Muon variants, median stable rank increases approximately in proportion to LoRA rank, from 5.1 to
37.5 (Figure~\ref{fig:geometry-main}, bottom). One hypothesis is that spreading an update across more directions limits
interference with existing representations. Two observations caution against reading too much into this. Stable
rank describes how update energy is distributed, not how knowledge is stored; and within the Muon variants, stable
rank rises with LoRA rank while retention stays flat. Stable rank is therefore a candidate mechanism, not an
established cause.

\begin{findingx}{D1}{Distributing updates across more directions does not necessarily improve retention.}
Muon utilizes more singular directions as adapter rank increases, yet its retention changes relatively little. This
suggests that the distribution of update energy alone is insufficient to explain why some adapters preserve existing
capabilities better than others.
\end{findingx}

\subsection{Does the alignment of successive updates matter?}
\label{app:geo-alignment}

In the sequential Med$\to$Legal adapters, AdamW's Legal increment is nearly orthogonal to its Medical update
(cosine 0.009--0.014), whereas the Muon variants' increments are partly aligned (0.15--0.24). Muon approximately
orthogonalizes individual matrix updates, but this does not ensure that updates learned across different domains
are mutually orthogonal. The observation comes from a single domain transition, and greater
alignment could also reflect structure shared between the medical and legal tasks, so interference cannot be
inferred from cosine similarity alone.

\begin{findingx}{D2}{Orthogonalizing individual updates does not guarantee separation between tasks.}
In the Medical-to-Legal transition, successive Muon updates exhibit greater alignment than AdamW updates despite
Muon's use of orthogonalization. This suggests that orthogonality during optimization and orthogonality between
learned task updates are distinct properties. The observation rests on a single domain transition.
\end{findingx}
\FloatBarrier

\FloatBarrier
\section{Datasets and Evaluation Protocol}
\label{app:data-eval}

All adapters are trained on \texttt{meta-llama/Llama-3.2-3B-Instruct} \citep{dubey2024llama3}. Every dataset revision,
partition and training order below was fixed before training.

\subsection{Training Datasets and Supervision}
\label{app:data-train}

\begin{table}[!htbp]
\centering
\small
\setlength{\tabcolsep}{4pt}
\begin{tabular}{@{}l >{\raggedright\arraybackslash}p{5.2cm} >{\raggedright\arraybackslash}p{3.4cm} r r@{}}
\toprule
\textbf{Dataset} & \textbf{Release (revision)} & \textbf{Rows removed} & \textbf{Train / Val.} & \textbf{Exposures} \\
\midrule
Medical-O1 & \texttt{medical-o1-reasoning-SFT}, English (\texttt{fc2c9e8}); 19,704 rows
  & 1,024 decontaminated, 42 duplicate stems & 5,000 / 500 & 5,000 \\
Domaino1s Legal & \texttt{cot\_legal\_2k.json}, Domaino1s GitHub (\texttt{c8e076c}); 2,036 rows
  & none & 1,472 / 200 & 5,008 \\
KodCode & \texttt{KodCode-V1} train, Complete style (\texttt{97d81f0}); 167,319 rows
  & 19,403 (filters, duplicates) & 5,000 / 500 & 5,000 \\
\bottomrule
\end{tabular}
\caption{\textbf{Training data.} Partitions were fixed once with seed 42 by SHA-256 ordering of stable row identities,
rather than a random shuffle, and are disjoint by normalized content hash. Exposures are the training examples consumed
over 313 optimizer steps at an effective batch size of 16.}
\label{tab:train-data}
\end{table}

\paragraph{Medical-O1.}
We use the English configuration of the stage-1 supervised fine-tuning data released with HuatuoGPT-o1
\citep{chen2025huatuogpto1}. GPT-4o wrote the reasoning traces and final responses for verifiable medical problems,
which the authors constructed from the MedQA-USMLE and MedMCQA training sets. Before partitioning, we screen questions
for overlap using five-word shingle containment of at least 0.5 or IDF-weighted unigram cosine similarity of at least 0.7.
We remove 1,024 examples associated with held-out MedMCQA questions or an earlier MedMCQA training subset, including 68
examples flagged against held-out questions, and a further 42 duplicate question stems. From the remaining eligible
examples, we draw 5,000 training and 500 validation examples, stratified by question format. The prompt is the raw
question, and the target is \texttt{\#\# Thinking} $\langle$trace$\rangle$ \texttt{\#\# Final Response}
$\langle$response$\rangle$, matching the authors' training template.

\paragraph{Domaino1s Legal.}
We use the released CoT-legal-2k dataset from Domaino1s \citep{chu2025domaino1s}. GPT-4o wrote its reasoning in four
tagged steps (\texttt{<SUMMARY>}, \texttt{<REASONING>}, \texttt{<EVIDENCE>}, \texttt{<CONCLUSION>}). The 2,036 rows form
two groups. The first 1,745 rows classify a Reddit legal-advice post into one of 11 topics. These topics match the
label set of the Legal Advice Reddit dataset of \citet{li2022parameter}, which Domaino1s cites, but we could not verify
row-level provenance. The remaining 291 rows come from eight LegalBench tasks: CUAD (228), MAUD (34), and four to eight
rows each from six further tasks. Re-rendering the upstream LegalBench rows traces 257 of these rows to upstream training
splits and none to test splits. The 34 MAUD examples \citep{wang2023maud} cannot be placed on either side of the split
and are therefore excluded from downstream evaluation.

We reserve 200 Reddit examples for validation, 300 for internal testing and 64 for diagnostic analysis, stratifying by legal topic; the internal test set is not used in this paper. The training set contains 1,181 Reddit examples and 291 LegalBench-derived examples (80.2\% and 19.8\%). We retain the structured reasoning tags in the released targets, whereas the Domaino1s authors describe removing them during fine-tuning. To match the training budget across domains, we use 5,008 training exposures, corresponding to approximately 3.4 passes over the legal training set.

\paragraph{KodCode.}
We use the Complete-style subset of KodCode-V1 \citep{xu2025kodcode}, in which the model implements a Python function from
its signature and docstring, so the function name imported by the tests is fixed. Solutions and unit tests were generated
by GPT-4o. Since the dataset has no official test split, we construct disjoint training, validation and evaluation
partitions from its training split. We remove rows without a tested function name (18,342), rows that KodCode marks as
similar to a public benchmark (similarity $\geq 0.9$; 1,015) and duplicates (46). We then sample 5,000 training examples,
500 validation examples and 1,000 evaluation problems, stratified across the ten KodCode subsets. No question identifier or
normalized content hash is shared between training and evaluation partitions. The training target is the reference
solution as bare code.

\paragraph{Shared supervision.}
Each prompt is a single user turn in the Llama-3 chat template without a system message. The loss is cross-entropy on the
target tokens and the closing \texttt{<|eot\_id|>}, with prompt tokens masked. No example is truncated at the maximum length
of 8,192 tokens. Every run takes 313 optimizer steps at an effective batch size of 16. Within a domain, every optimizer and
rank sees the same example order. At each rank, all nine specialists start from one fixed LoRA initialization with $B=0$.
A sequential stage instead starts from its parent's final adapter, with fresh optimizer state, a restarted learning-rate
schedule (3\% warm-up followed by linear decay) and the specialist's example order for that domain. All evaluations use the
final adapter, without checkpoint selection or early stopping.

\subsection{Evaluation Benchmark Composition}
\label{app:data-bench}

\begin{table}[!htbp]
\centering
\small
\setlength{\tabcolsep}{4pt}
\begin{adjustbox}{max width=\linewidth}
\begin{tabular}{@{}l l l r l@{}}
\toprule
\textbf{Benchmark} & \textbf{Source (revision)} & \textbf{Split} & \textbf{Items} & \textbf{Selection} \\
\midrule
MedMCQA \citep{pal2022medmcqa} & \texttt{openlifescienceai/medmcqa} (\texttt{91c6572}) & validation$^a$ & 1,000 & stratified by subject \\
LegalBench \citep{guha2023legalbench} & \texttt{nguha/legalbench} (\texttt{daec823}) & test & 1,660 & 18 tasks, $\leq$100 each \\
KodCode \citep{xu2025kodcode} & \texttt{KodCode/KodCode-V1} (\texttt{97d81f0}) & held out$^b$ & 1,000 & stratified by subset \\
ARC-Challenge \citep{clark2018arc} & \texttt{allenai/ai2\_arc} (\texttt{210d026}) & validation & 299 & complete split \\
BoolQ$^c$ \citep{clark2019boolq} & \texttt{google/boolq} (\texttt{35b264d}) & validation & 500 & SHA-256 order \\
HellaSwag \citep{zellers2019hellaswag} & \texttt{Rowan/hellaswag} (\texttt{218ec52}) & validation & 500 & SHA-256 order \\
PIQA \citep{bisk2020piqa} & \texttt{ybisk/piqa} (\texttt{142c512}) & validation & 500 & SHA-256 order \\
MATH-500 \citep{lightman2024verify} & \texttt{HuggingFaceH4/MATH-500} (\texttt{6e4ed1a}) & test & 500 & complete \\
\bottomrule
\end{tabular}
\end{adjustbox}
\caption{\textbf{Evaluation benchmarks.} $^a$MedMCQA test labels are not released. $^b$KodCode has no test split; the
1,000 problems are held out from the same filtered pool as the training rows. $^c$Evaluated without its supporting
passage. ARC-Challenge, BoolQ, HellaSwag and PIQA together form the Commonsense benchmark (1,799 questions).}
\label{tab:benchmarks}
\end{table}

The Commonsense benchmark combines the full ARC-Challenge validation split with the first 500 validation examples of
BoolQ, HellaSwag and PIQA in a fixed SHA-256 ordering. We compute pooled accuracy across all 1,799 questions. BoolQ prompts
contain the question and answer options without the associated passage. This closed-book configuration is used
consistently for the base model and all adapters (Appendix~\ref{app:boolq}).

\begin{table}[!htbp]
\centering
\small
\setlength{\tabcolsep}{4pt}
\begin{adjustbox}{max width=\linewidth}
\begin{tabular}{@{}l l c r r l@{}}
\toprule
\textbf{Task} & \textbf{Reasoning type} & \textbf{Classes} & \textbf{Items} & \textbf{Train rows} & \textbf{License} \\
\midrule
Abercrombie & Rule application/conclusion & 5 & 95 & -- & CC BY 4.0 \\
Citation prediction classification & Rule recall & 2 & 100 & -- & CC BY 4.0 \\
Consumer contracts QA \citep{kolt2022predicting} & Interpretation & 2 & 100 & 4 & CC BY-NC 4.0 \\
Contract QA & Interpretation & 2 & 80 & -- & CC BY 4.0 \\
Corporate lobbying & Issue spotting & 2 & 100 & -- & CC BY 4.0 \\
CUAD \citep{hendrycks2021cuad} & Interpretation & 2 & 100 & 228 & CC BY 4.0 \\
Diversity 1 & Rule application/conclusion & 2 & 100 & -- & CC BY 4.0 \\
Hearsay & Rule application/conclusion & 2 & 94 & -- & CC BY 4.0 \\
Insurance policy interpretation & Interpretation & 3 & 100 & 5 & CC BY 4.0 \\
Learned Hands & Issue spotting & 2 & 100 & -- & CC BY-NC-SA 4.0 \\
NYS judicial ethics & Rule recall & 2 & 100 & -- & MIT \\
Personal jurisdiction & Rule application/conclusion & 2 & 50 & 4 & CC BY 4.0 \\
Privacy policy QA \citep{ravichander2019question} & Interpretation & 2 & 100 & 8 & MIT \\
SCALR & Rhetorical analysis & 5 & 100 & -- & CC BY 4.0 \\
Telemarketing sales rule & Application/conclusion & 2 & 47 & -- & CC BY 4.0 \\
Textualism --- dictionaries & Rhetorical analysis & 2 & 100 & 4 & CC BY-NC 4.0 \\
Textualism --- plain meaning & Rhetorical analysis & 2 & 100 & 4 & CC BY-NC 4.0 \\
UCC v.\ common law & Application/conclusion & 2 & 94 & -- & CC BY 4.0 \\
\midrule
\textbf{Total} & & & \textbf{1,660} & \textbf{257} & \\
\bottomrule
\end{tabular}
\end{adjustbox}
\caption{\textbf{LegalBench evaluation composition.} We evaluate 18 tasks using upstream test examples, with at most 100
examples per task. Train rows counts the distinct Domaino1s training examples traced to the same task's upstream training
split; seven tasks contribute such examples. Reasoning types and licenses follow the LegalBench task documentation. We
report the unweighted mean of the 18 task accuracies.}
\label{tab:legalbench}
\end{table}

We sample up to 100 examples per task, stratifying by configuration and reference label; six tasks contribute all of their
47--95 eligible examples. CUAD and Learned Hands are evaluated over 29 and 14 configurations, respectively. Before sampling,
we remove 406 candidate test rows that share a document with a training example (CUAD 400, the two textualism tasks one
each, and Learned Hands four, by normalized equality with a training Reddit post). MAUD is excluded because its training
rows cannot be placed on either side of the upstream split. Prompts are zero-shot: the eight tasks rendered by Domaino1s
(the seven training-contributing tasks and SCALR) use its renderings, and the remaining ten use one template built from the
upstream instruction. We acknowledge the Learned Hands dataset from Suffolk LIT Lab\footnote{Learned Hands, developed by the Suffolk LIT Lab and the
Stanford Legal Design Lab: \url{https://spot.suffolklitlab.org/data/\#learnedhands}.} and the Vague Contracts policy--claim
pairs used in the insurance policy interpretation task.\footnote{Vague Contracts insurance policy--claim pairs:
\url{https://github.com/madiganbrodsky/vague_contracts}.}

\subsection{Prompting, Decoding and Scoring}
\label{app:data-protocol}

\paragraph{Prompting and decoding.}
Each benchmark has a Direct prompt that asks for the answer in a fixed format: \texttt{Final answer: <letter>} for MedMCQA and
Commonsense, \texttt{FINAL\_ANSWER: <answer>} for LegalBench, a fenced Python block for KodCode, and \texttt{\textbackslash
boxed\{\}} for MATH-500. The CoT prompt appends ``Let's think step by step.''; for KodCode, it asks the model to think step
by step about what the function needs to do. We generate one response per item for each of three evaluation seeds. In our reproducibility checks, repeated inference with identical seeds reproduced 44--83\% of generated responses exactly, with benchmark scores varying by at most 1.4\,pp. This variation is consistent with nondeterminism during batched inference.

\begin{table}[!htbp]
\centering
\small
\begin{tabular}{l l}
\toprule
\textbf{Parameter} & \textbf{Value} \\
\midrule
Base model & Llama-3.2-3B-Instruct, bf16 \\
Evaluation framework & vLLM 0.6.3, with adapters loaded separately from the frozen base weights \\
Prompting modes & Direct and CoT \\
Decoding method & Sampling \\
Temperature & 0.8 \\
Top-p & 1.0 \\
Top-k & Disabled ($-1$) \\
Samples per prompt per seed & 1 \\
Evaluation seeds & 1001, 2001, 3001 \\
Per-item sampling seed & Hash of evaluation seed and item ID; shared by Direct and CoT \\
Training seed & 42 \\
Maximum context length & 131,072 tokens \\
Generation budget & Context length minus prompt length \\
Additional LegalBench ceiling & 16,384 generated tokens \\
Termination & End-of-sequence tokens (\texttt{<|end\_of\_text|>}, \texttt{<|eom\_id|>}, \texttt{<|eot\_id|>}) \\
Checkpoint & Final adapter; no checkpoint selection \\
Bootstrap resamples & 2,000 \\
Confidence intervals & Paired 95\% bootstrap \\
Score aggregation & Mean over three decoding seeds \\
\bottomrule
\end{tabular}
\caption{\textbf{Evaluation configuration.} All adapters and the base model use the same prompting and decoding
settings. No generation ended without an end-of-sequence token or exhausted its context budget, and the LegalBench
generation ceiling was never reached (longest output 12,511 tokens).}
\label{tab:eval-config}
\end{table}

\paragraph{Scoring.}
For MedMCQA and Commonsense, we extract the answer letter from the last recognized answer cue, falling
back to a leading answer letter. LegalBench uses the last \texttt{FINAL\_ANSWER:} cue and maps the extracted answer to the
task's label set. Missing or invalid answers are counted as incorrect. For KodCode, we concatenate all generated Python code blocks, using the complete response when no code block is detected. We execute the resulting program against the reference unit tests in a sandbox with a 60-second CPU limit, 4\,GB of memory and no network access. A solution passes only if all tests succeed. Items whose test file fails to run (0.49\% of evaluated outputs) are excluded from the denominator for the base
model and all adapters alike. MATH-500 compares the last \texttt{\textbackslash boxed\{\}} expression with the reference
using string, exact-rational, numeric and structural equivalence rules.

\paragraph{Confidence intervals and hardware.}
Changes relative to the base model are formed per evaluation seed and then averaged. We estimate 95\% confidence intervals
using 2,000 paired bootstrap resamples of evaluation items. One resampling is shared by all models and recomputes all three
seeds. LegalBench is resampled within each task, and out-of-domain intervals combine the resamples of their component
benchmarks. These intervals reflect evaluation variation, not training-seed variation. Most evaluations were conducted on NVIDIA A100 80\,GB GPUs. The Medical-O1 PH-Muon adapters were evaluated on NVIDIA H100 NVL GPUs for non-LegalBench benchmarks. All LegalBench evaluations used A100 GPUs. Cross-host reproducibility checks showed differences in approximately 1\% of item-level outcomes.

\subsection{Training--Evaluation Overlap and Robustness}
\label{app:data-overlap}

We check every training set against every evaluation set at three levels: exact normalized-prompt and document-hash
matches, upstream split provenance, and a word 13-gram screen. For the 13-gram screen, we normalize case and punctuation
and discard 13-grams that occur in more than 1\% of either set. We flag an evaluation item as a near-duplicate when more
than half of its 13-grams occur in the training data. No evaluation item exactly matches a training item, and the screen
finds no near-duplicates for Commonsense, MATH-500 or any cross-domain pair.

\paragraph{Legal.}
Seven LegalBench tasks (650 of the 1,660 evaluation items) also contribute training examples, but always from the opposite
side of the upstream train/test split: all 257 traceable training examples come from upstream training splits and all
evaluation items from upstream test splits. Before sampling, we remove 406 candidate evaluation items that match training examples under our document-level equality check. No such exact matches remain in the final evaluation set. A separate 13-gram overlap analysis identifies 21 candidate matches, none of which duplicates a complete training example. The 15
CUAD items share only the task's fixed question sentence and contain different clauses. The six insurance items reuse a
training policy with a different claim, and in five of them the reference answer differs from the training example.
Removing all 21 items changes the LegalBench score change of every evaluated adapter by at most 0.18\,pp in either
prompting mode. Learned Hands draws on the same subreddit as the Reddit training rows; after removing the four matching
posts, no evaluation item equals or contains a training post.

\paragraph{Medical.}
Medical-O1 includes questions derived from the MedQA-USMLE and MedMCQA training sets, while our MedMCQA evaluation questions come from its validation split.
Before training, we remove 68 Medical-O1 examples flagged against held-out MedMCQA questions. No evaluation question has a
verbatim or near-verbatim counterpart (maximum shingle containment 0.63), and 16 of the 1,000 have a reworded counterpart in
the source data under the lexical screen. The final 5,000 training examples share no exact match or near-duplicate with the
evaluation set. Because both detectors are lexical, a full rewrite of the same exam item would not be detected.

\paragraph{Code.}
Training and evaluation problems come from one synthetic pool and share no question identifier or normalized content hash.
Four evaluation problems restate a classic training problem generated from a different KodCode seed. Removing them changes
the KodCode score change by at most 0.20\,pp (median 0.07\,pp).

We cannot independently establish whether the pretrained model encountered these benchmarks during pretraining. Although all adapters share the same pretrained model, potential pretraining exposure may influence absolute benchmark scores and their interpretation.

\subsection{Sensitivity to BoolQ Exclusion}
\label{app:boolq}

Since BoolQ questions were presented without their supporting passages, we examine whether their inclusion affects our
conclusions. Using the saved per-item predictions of the base model and all 84 configurations, we recompute every
Commonsense-dependent metric over ARC-Challenge, HellaSwag and PIQA, comprising 1,299 examples. We retain the original
training runs, validation losses, evaluation examples for the remaining benchmarks and paired bootstrap procedure.

Excluding BoolQ changes out-of-domain performance by at most 1.37\,pp across all configurations and at most 0.89\,pp for the
specialists, general performance by at most 1.79\,pp, and merge-minus-sequential differences by at most 1.02\,pp. The
pooled adaptation--retention correlations of Figure~\ref{fig:acq-ret-main} remain $-0.92$ under Direct prompting and $-0.94$
under CoT prompting. Within each optimizer, the correlations change by at most 0.07; they remain strong for both Muon
variants ($p<0.01$) and inconclusive for AdamW ($p\geq0.11$). Both Muon variants retain their advantage over AdamW across
all 56 matched settings, and three-domain merging continues to outperform sequential adaptation in all 24 comparisons
(Table~\ref{tab:boolq}).

\begin{table}[!htbp]
\centering
\small
\setlength{\tabcolsep}{5pt}
\begin{adjustbox}{max width=\linewidth}
\begin{tabular}{l c c}
\toprule
\textbf{Metric} & \textbf{Original} & \textbf{Without BoolQ} \\
\midrule
Commonsense evaluation examples & 1,799 & 1,299 \\
Base Commonsense accuracy, Direct / CoT (\%) & 67.15 / 68.76 & 68.80 / 69.95 \\
Specialist retention, AdamW (pp) & $-10.33$ to $-1.54$ & $-10.48$ to $-1.65$ \\
Specialist retention, Muon variants (pp) & $-1.36$ to $+0.70$ & $-1.49$ to $+0.80$ \\
\addlinespace
Figure~\ref{fig:acq-ret-main} pooled $\rho$, Direct / CoT & $-0.92$ / $-0.94$ & $-0.92$ / $-0.94$ \\
\quad within AdamW / Whole Muon / PH-Muon, Direct & $-0.48$ / $-0.89$ / $-0.76$ & $-0.48$ / $-0.90$ / $-0.74$ \\
\quad within AdamW / Whole Muon / PH-Muon, CoT & $-0.32$ / $-0.79$ / $-0.90$ & $-0.25$ / $-0.85$ / $-0.90$ \\
Figure~\ref{fig:acq-ret} pooled $\rho$ (LegalBench excluded), Direct / CoT & $-0.79$ / $-0.94$ & $-0.79$ / $-0.95$ \\
\addlinespace
Whole Muon retention advantage over AdamW & 56/56 & 56/56 \\
PH-Muon retention advantage over AdamW & 56/56 & 56/56 \\
PH-Muon within 1.7\,pp of Whole Muon & 271/280 & 271/280 \\
Med$\to$Legal$\to$Code general, $r{=}32$, Direct (AdamW / Whole / PH) & $-14.6$ / $-9.7$ / $-9.1$ & $-16.0$ / $-10.6$ / $-10.1$ \\
Two-domain merging advantage, Muon variants & 16/16 & 16/16 \\
Three-domain merging advantage & 24/24 & 24/24 \\
Three-domain merging improvement (pp) & 6.1--11.5 & 6.1--12.3 \\
\bottomrule
\end{tabular}
\end{adjustbox}
\caption{\textbf{Sensitivity to excluding closed-book BoolQ questions.} All affected metrics are recomputed from saved
predictions. Retention comparisons cover seven adaptation settings, four ranks and two prompting modes. Three-domain
merging comparisons cover three optimizers, four ranks and two prompting modes. Within-optimizer correlations use the 12
specialists of each optimizer.}
\label{tab:boolq}
\end{table}

Seven of 168 retention intervals change whether they exclude zero, all for Muon-variant adapters whose
retention lies within 1.5\,pp of the base model. Eight general-performance rankings change among differences of at most 0.31\,pp. The number of
PH-Muon versus Whole Muon intervals excluding zero changes from 17 above and 9 below to 15 above and 8 below. The main
conclusions regarding adaptation, retention and adapter merging remain unchanged. This analysis demonstrates robustness to
excluding BoolQ; it does not establish equivalence to standard passage-based BoolQ evaluation.

\FloatBarrier
\section{Methodology}
\label{sec:methodology}

We study how optimizer choice affects what a language model learns during domain adaptation and how well it preserves existing capabilities. We first train a separate LoRA adapter for each domain to measure the effect of adapting to that domain alone. We then compare two ways of extending the model across domains: continuing the same adapter on successive domains or merging independently trained specialists.

\subsection{Controlled LoRA Adaptation}
\label{sec:controlled-lora}

We freeze Llama-3.2-3B-Instruct and apply LoRA \citep{hu2022lora} to the query, key, value, and output projections of attention and the gate, up, and down projections of the feed-forward network in all 28 layers. For each frozen weight matrix $W_0$, the adapted weight is
\begin{equation}
    W = W_0 + \frac{\alpha}{r} BA,
    \label{eq:lora-update}
\end{equation}
where $A$ and $B$ are trainable factors and $r$ is the adapter rank. We evaluate $r \in \{8,16,32,64\}$ and set $\alpha=r$, keeping the multiplier on $BA$ equal to one at every rank.

At each rank, all nine independently trained specialists share the same initial LoRA weights. Within each domain, the three optimizers process identical training examples in the same order. During sequential adaptation, each optimizer continues from its own previous checkpoint. We minimize token-level cross-entropy over the assistant's response and train for 313 optimizer steps per domain with an effective batch size of 16. All runs use a peak learning rate of $10^{-5}$, with linear warm-up over the first 3\% of steps followed by linear decay to zero. We evaluate the final adapter after each stage. We keep the training schedule fixed across optimizers and measure the resulting differences in update magnitude and adaptation strength. We do not tune the learning rate separately for each optimizer.

\subsection{Optimizer Choice and Update Granularity}
\label{sec:optimizers}

We compare three ways of updating LoRA parameters. AdamW updates individual parameters using gradient statistics, Whole Muon orthogonalizes updates at the matrix level, and PH-Muon applies this operation separately to individual attention heads in selected projections. This comparison allows us to examine whether the granularity of orthogonalization affects adaptation and retention.

\paragraph{AdamW.}
AdamW \citep{loshchilov2019adamw} updates both LoRA factors using element-wise estimates of the first and second gradient moments. We use $\beta_1=0.9$ and $\beta_2=0.999$. Weight decay is zero for all three optimizers.

\paragraph{Whole Muon.}
Whole Muon, the standard form of Muon, operates on each LoRA factor as a matrix. For each $A$ and $B$, it forms a Nesterov momentum update with coefficient 0.95 and applies five Newton--Schulz iterations to approximately orthogonalize the update. For a factor with $m$ rows and $n$ columns, it scales the resulting update by $\sqrt{\max(1,m/n)}$ before applying the learning rate.

\paragraph{Per-Head Muon.}
Per-Head Muon (PH-Muon) uses the same update rule but changes where orthogonalization is applied. In the query, key, and value projections, the rows of $B$ correspond to attention-head outputs. We split the momentum update for $B$ into blocks of 128 rows, one per head, and orthogonalize and scale each block independently. Llama-3.2-3B-Instruct has 24 query heads and eight key/value heads, giving 24 blocks for the query projection and eight each for the key and value projections. This changes the update for 84 of the 392 trainable LoRA tensors. All $A$ factors and the remaining $B$ factors follow Whole Muon, so the two variants use the same adapter architecture and parameter count.

\subsection{Sequential Adaptation and Adapter Merging}
\label{sec:adaptation-strategies}

\paragraph{Independent specialists.}
We train medical, legal, and code adapters separately from the same frozen base model. Each specialist provides a reference for how much the model learns about one domain and how performance changes on tasks outside it.

\paragraph{Sequential adaptation.}
We start with the medical specialist and continue training the same adapter on legal data and then on code. At each transition, we carry forward the LoRA weights, reset the optimizer state, and restart the learning-rate schedule. Each stage uses the same examples, order, and training budget as its corresponding independent specialist. For example, the legal specialist and the sequential adapter see identical legal data, but the sequential adapter enters that stage with weights learned during medical training. We evaluate after each stage to track performance on the new domain, earlier domains, and general tasks.

\paragraph{Adapter merging.}
Sequential training repeatedly modifies the same adapter, potentially introducing interference between domains. Training specialists independently allows each domain to be learned in isolation before their updates are combined. We use \emph{equal-weight additive merging} of independently trained specialists that share the same base model, optimizer, and source rank, and refer to the result as an additive merge. For $k$ specialists, we take the equal-weight mean of their learned updates to each projection:
\begin{equation}
    \Delta W_{\mathrm{merge}}
    = \frac{1}{k}\sum_{i=1}^{k} \Delta W_i
    = \frac{1}{k}\sum_{i=1}^{k} B_i A_i.
    \label{eq:adapter-merge}
\end{equation}
Concatenating and scaling the LoRA factors represents this mean exactly and requires no further training. We compare the medical--legal merge with the second sequential checkpoint and the medical--legal--code merge with the third. Both comparisons cover the same training domains. The merged adapters have ranks $2r$ and $3r$, respectively, while the sequential adapter retains rank $r$.

\begin{table*}[t]
\centering
\small
\setlength{\tabcolsep}{5pt}
\renewcommand{\arraystretch}{1.12}
\begin{tabular}{@{}p{4.6cm} p{3.9cm} p{3.9cm} r@{}}
\toprule
\textbf{Dataset} & \textbf{Source or composition} & \textbf{Target or metric} & \textbf{Examples} \\
\midrule
\rowcolor{cyan!10}\multicolumn{3}{@{}l}{\textit{Training datasets}} & \textit{Train / Val.} \\
Medical-O1 \citep{chen2025huatuogpto1} & Medical reasoning SFT & Reasoning trace and response & 5,000 / 500 \\
Domaino1s Legal \citep{chu2025domaino1s} & CoT-legal-2k & Tagged reasoning and conclusion & 1,472 / 200 \\
KodCode \citep{xu2025kodcode} & KodCode-V1, Complete & Python function implementation & 5,000 / 500 \\
\midrule
\rowcolor{cyan!10}\multicolumn{3}{@{}l}{\textit{Evaluation benchmarks}} & \textit{Test items} \\
MedMCQA \citep{pal2022medmcqa} & Validation subset & Multiple-choice accuracy & 1,000 \\
LegalBench \citep{guha2023legalbench} & 18 tasks & Mean task accuracy & 1,660 \\
KodCode & Held-out problems & Unit-test pass rate & 1,000 \\
Commonsense & ARC-C, BoolQ$^\ast$, HellaSwag, PIQA & Pooled accuracy & 1,799 \\
MATH-500 \citep{lightman2024verify} & MATH test subset \citep{hendrycks2021math} & Answer equivalence & 500 \\
\bottomrule
\end{tabular}

\caption{Training datasets and evaluation benchmarks. Training counts indicate training and validation examples. All training targets were generated by GPT-4o. Legal examples are repeated to match the 313-step training budget. $^\ast$BoolQ questions are evaluated without their supporting passages. Dataset composition, scoring and evaluation protocols are provided in Appendix~\ref{app:data-eval}.}
\label{tab:data}
\end{table*}

\subsection{Measuring Adaptation and Retention}
\label{sec:adaptation-retention}

\paragraph{Adaptation strength.}
We measure how much the validation loss on the training domain decreases during each training stage (the \emph{validation-loss reduction}). A larger reduction indicates that the model has become better at predicting responses from that domain.

\paragraph{Downstream performance.}
We evaluate task-specific capabilities separately because a lower validation loss does not necessarily translate into better task performance. For example, Medical-O1 validation loss measures progress on medical response generation, while MedMCQA evaluates transfer to medical multiple-choice questions.

\paragraph{Out-of-domain retention.}
We average the score changes on benchmarks outside the adapter's training domains, giving each benchmark equal weight (the \emph{out-of-domain change}). Scores are measured relative to the base model in percentage points (pp). Negative values indicate degradation. The eligible benchmarks change as new domains are introduced.

\paragraph{General performance.}
To compare successive training stages on a fixed set of benchmarks, we compute the equally weighted mean of the score changes on Commonsense and MATH-500 (the \emph{general score change}). The Commonsense score itself is calculated by pooling all 1,799 evaluation examples across its four constituent benchmarks.

\paragraph{Evaluation uncertainty.}
Each benchmark score averages three decoding seeds. We compute paired 95\% bootstrap intervals by resampling evaluation examples. All benchmark-evaluated adapters use training seed~42, so these intervals exclude variation across training runs.

Throughout the paper, we primarily use \emph{forgetting} to describe performance degradation relative to the base model. We separately examine changes on previously trained domains across sequential checkpoints (Section~\ref{sec:sequential}).

\FloatBarrier
\section{Additional Figures}
\label{app:ws-figures}

\begin{figure}[!htbp]
\centering
\includegraphics[width=0.9\linewidth]{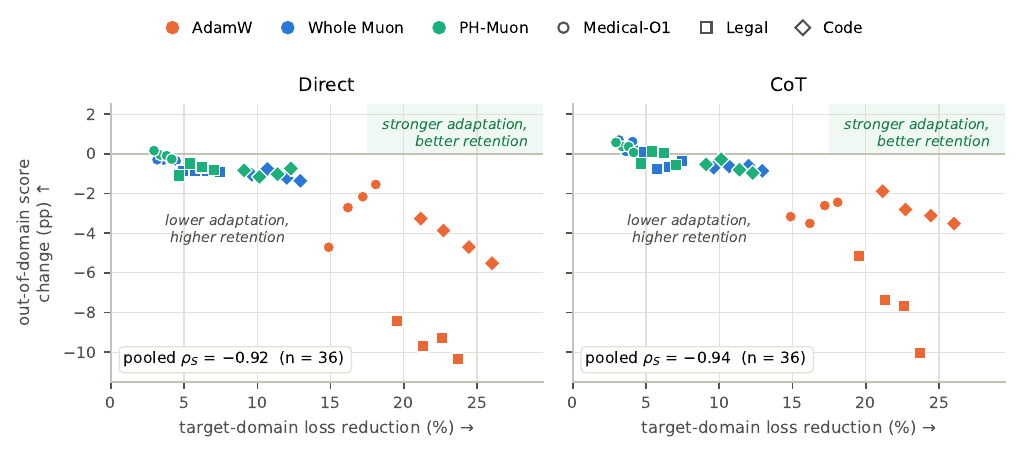}
\caption{\textbf{Adaptation strength versus retention for the 36 main specialists, Direct and CoT} (three domains,
three optimizers, four ranks). x: reduction in validation loss on the training domain, as a percentage of the base
model's validation loss. y: out-of-domain change, as in Table~\ref{tab:brief}. $\rho_S$: pooled Spearman
correlation. Shaded upper right: an illustrative target region combining strong adaptation with high retention; its
boundaries are not a threshold. A robustness check excluding LegalBench is in Figure~\ref{fig:acq-ret}.}
\label{fig:ws-acq-ret-both}
\end{figure}

\begin{figure}[!htbp]
\centering
\includegraphics[width=0.82\linewidth]{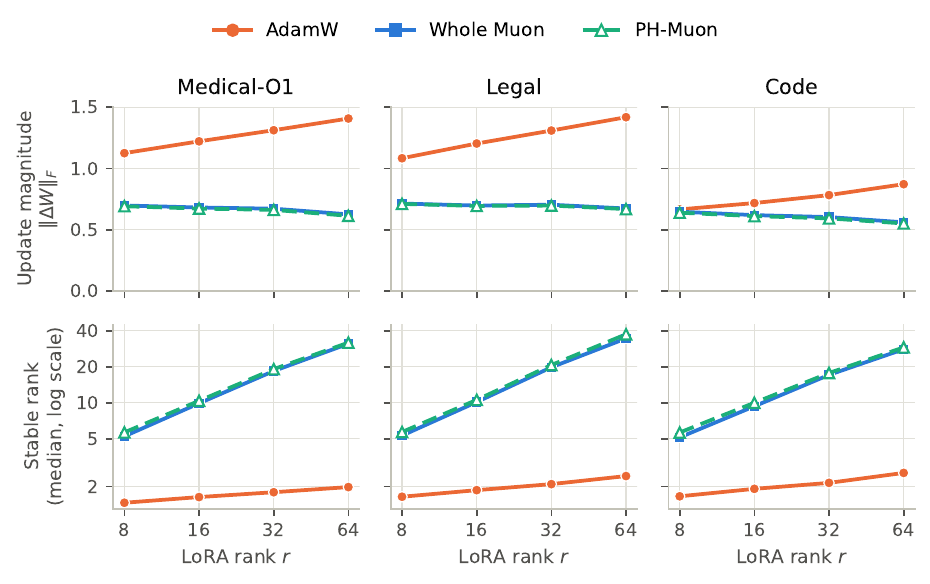}
\caption{\textbf{Final update geometry of the 36 specialists.} Top, update magnitude: Frobenius norm of the effective
update $\Delta W=(\alpha/r)BA$ ($=BA$, since $\alpha=r$), pooled over all 196 adapted modules; same scale in every
panel. Bottom, stable rank: per-module $\lVert\Delta W_m\rVert_F^2/\lVert\Delta W_m\rVert_2^2$, median over the 196
modules (log scale). PH-Muon is dashed because it nearly overlaps Whole Muon. Final checkpoint (step 313).}
\label{fig:geometry-main}
\end{figure}

\begin{figure}[!htbp]
\centering
\includegraphics[width=0.9\linewidth]{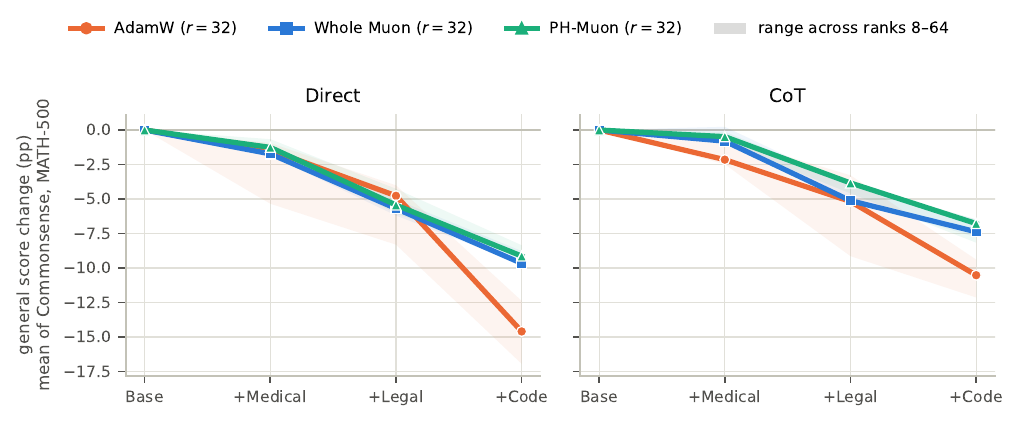}
\caption{\textbf{General score change across sequential stages.} Mean score change from the base model (pp) on
Commonsense and MATH-500 after each stage of Base$\to$Medical$\to$Legal$\to$Code; the same adapter is continued at
every stage (fresh optimizer state, restarted schedule). Lines: rank 32. Shaded bands: range across ranks 8--64
(minimum to maximum), not a confidence interval. Direct (left) and CoT (right). One training seed per adapter.}
\label{fig:sequential}
\end{figure}

Figure~\ref{fig:ws-acq-ret-both} shows both prompting modes of Figure~\ref{fig:acq-ret-main},
Figure~\ref{fig:geometry-main} gives the per-domain update geometry condensed in Figure~\ref{fig:ws-geometry}, and
Figure~\ref{fig:sequential} traces general performance across the sequential stages summarized in
Section~\ref{sec:sequential}.

\FloatBarrier
\section{Additional Results}
\label{app:ws-results}

\paragraph{Adapter rank.}
Increasing LoRA rank affects retention differently across domains. AdamW retains more performance at higher ranks
after medical adaptation but less after code adaptation, while the Muon variants stay close to the base model at
every rank (Figure~\ref{fig:rank-sweep}).

\paragraph{Earlier domains during sequential training.}
Performance also declines on previously trained domains. At rank 32 under Direct prompting, AdamW's LegalBench
improvement falls from 7.8 to 3.4\,pp after Code training, and both Muon variants lose more than 3\,pp on
LegalBench during this transition (Table~\ref{tab:merge}). Because LegalBench is sensitive to response formatting,
we treat these as benchmark declines rather than definitive evidence of lost legal knowledge.

\paragraph{Sequential versus Code-only general performance.}
Sequential adaptation also reduces general performance relative to Code-only training under all three optimizers,
with the largest decline observed for AdamW (Table~\ref{tab:seq-main}). Compared with AdamW, the sequential Muon
variants retain about 5\,pp more general performance but score about 13\,pp lower on Code execution.

\paragraph{Response behavior on MedMCQA.}
In contrast to the KodCode extraction failures, the Medical adapter's decline on MedMCQA mainly reflects incorrect
answers rather than unparseable outputs (Table~\ref{tab:format}).

\end{document}